\pdfoutput=1
\documentclass{article}

\usepackage{PRIMEarxiv}

\usepackage[utf8]{inputenc}
\usepackage[T1]{fontenc}
\usepackage{amsmath}
\usepackage{amssymb}
\usepackage{amsthm}
\usepackage{booktabs}
\usepackage{microtype}
\usepackage{graphicx}
\usepackage{placeins}
\usepackage{fancyhdr}
\usepackage[round]{natbib}
\usepackage{url}
\usepackage{fontawesome5}
\usepackage{hyperref}
\hypersetup{colorlinks=true, linkcolor=blue, citecolor=blue, urlcolor=blue}
\hypersetup{pdftitle={Learning to Share, Not to Reason: What Recursive Collective Intelligence Teaches LLM Agent Groups},
  pdfauthor={Di Zhu, Zihan Chen, Lei Nico Zheng},
  pdfkeywords={recursive collective intelligence, recursive self-improvement, multi-agent LLM systems, LLM agents, collective intelligence, hidden profile, information sharing, multi-agent debate, self-training, distributed information}}

\newcommand{\G}[1]{$G_{#1}$}
\newcommand{\E}{\mathbb{E}}
\newtheorem{proposition}{Proposition}
\newtheorem{lemma}{Lemma}
\newtheorem{hypothesis}{Hypothesis}

\title{Learning to Share, Not to Reason:\\What Recursive Collective Intelligence\\Teaches LLM Agent Groups}

\author{
  Di Zhu \\
  Stevens Institute of Technology \\
  Hoboken, NJ, USA \\
  \texttt{dzhu1@stevens.edu} \\
  \And
  Zihan Chen \\
  Stevens Institute of Technology \\
  Hoboken, NJ, USA \\
  \texttt{zchen61@stevens.edu} \\
  \And
  Lei Nico Zheng \\
  University of Massachusetts Boston \\
  Boston, MA, USA \\
  \texttt{lei.zheng@umb.edu} \\
}

\newcommand{\repourl}{https://github.com/dgtql/rci-learning-to-share}
\projectline{\href{\repourl}{\mbox{\raisebox{-1.1pt}{\color{black}\large\faGithub}\hspace{0.45em}\repourl}}}

\begin{document}
\maketitle
\enlargethispage{2\baselineskip}
{\renewcommand{\thefootnote}{}\footnotetext{The code and data for this paper are publicly available at \href{\repourl}{\repourl}.}}

\begin{abstract}
Recursive collective intelligence (RCI) is the collective counterpart of recursive self-improvement: a group of large language model (LLM) agents is trained on its own verified discussions, generation after generation, and its accuracy on tasks with distributed information rises without answer labels. We ask what such a multi-agent system learns. We rebuild the RCI chain of \citet{he2026rci} with a 4B model and low-rank adapters on one consumer GPU, run four generations in two independent lineages, and write group accuracy as a sum over the number of private facts available to an agent. The distribution of available facts measures sharing, accuracy at a given number of facts measures reasoning, and 7{,}326 runs let us measure both. (1)~Sharing improves in every generation: the share of runs with every private fact stated rises from 0 to about 0.86, while accuracy reaches 0.80 after one generation and gains only 0.03 in the next three. (2)~Reasoning does not move: on HiddenBench an agent with every fact available is right 0.84 to 0.89 of the time in every generation, and one curve per lineage reproduces the accuracy of all eight trained models within 0.03. With that curve fixed, accuracy under RCI is bounded by 0.86 to 0.87, below the 0.92 of one agent given every fact. (3)~One generation of RCI is worth two extra copies of every fact, and a model of transmission and integration predicts accuracy at each level of redundancy: training makes facts arrive, and an arrived fact is used about four times in five. (4)~Recursion needs the group's latest output: continuing on the untrained model's output loses sharing and costs 0.10 to 0.14 in accuracy at the third generation. On hidden-profile tasks, RCI removes a communication failure and leaves the reasoning of the members where it was: the recursion compounds the behaviour that its check rewards, and the base model's reasoning caps accuracy.
\end{abstract}

\keywords{recursive collective intelligence \and recursive self-improvement \and multi-agent LLM systems \and LLM agents \and collective intelligence \and hidden profile \and information sharing \and multi-agent debate \and self-training \and distributed information}

\section{Introduction}
\label{sec:intro}

When the facts that decide a question are spread over the members of a group, the group can work out the answer only if the members tell each other what they alone know. Human groups are poor at this. In the hidden-profile paradigm of \citet{stasser1985pooling}, discussion dwells on the facts everybody already holds, and the facts held by a single member are mentioned far less often \citep{lu2012hidden}. A human group's performance is not strongly correlated with the intelligence of its members, and it is correlated with their social sensitivity and with how evenly they take turns in conversation \citep{woolley2010evidence}. Groups of language-model agents fail in the same way. On HiddenBench, a set of 65 hidden-profile decisions, \citet{li2026hiddenbench} report that groups reach about 30\% when information is distributed, against about 81\% for one agent with complete information, and that neither model scale nor individual reasoning ability reliably predicts how well a group does.

\citet{he2026rci} recently showed that training can close much of this gap. In their \emph{recursive collective intelligence} (RCI), a group plays training tasks, a protocol check keeps the turns in which a member states its private facts, the next generation is trained on those turns, and the procedure repeats; no answer label is used. Performance rises over generations, on hidden-profile tasks and on two further benchmarks. RCI carries recursive self-improvement from a single system to a group. In recursive self-improvement a system improves what produces its next version: a scaffolding program that improves itself \citep{zelikman2024stop}, or a coding agent that modifies its own code and validates each change \citep{zhang2026dgm}. In RCI the loop runs through the discussion of a group, and what is fed back is what the group's own protocol has verified.

That result raises the question of what the next generation has learned. \citet{he2026rci} show that it is not a better solver: a trained agent that works alone with every fact is as accurate as before, so the gain belongs to the group. A group, however, can gain in two ways. Its members may have learned to \emph{share}, that is, to put their private facts on the table. Or they may also have learned to \emph{reason} better with what is on the table, which in a discussion means finding and weighing facts that are scattered over other agents' turns. Research on human groups keeps the two apart. Groups fail hidden profiles because unique facts are not pooled \citep{stasser1985pooling}, and individuals who are shown a complete exchange of the facts still mostly fail, because they weigh the facts by the option they already prefer \citep{greitemeyer2003preference}. The two readings predict different limits. If RCI only teaches sharing, accuracy must stop rising once the facts are out, at a level set by how well the model reasons when it has all of them, and more generations cannot pass that level. They also suggest different remedies when a deployed group underperforms: more training of the same kind in one case, and a stronger model or a better presentation of shared facts in the other.

We make the two readings measurable. Group accuracy is, exactly, a sum over the number $m$ of private facts an agent has available, of the probability of having $m$ facts times the accuracy with $m$ facts (Section~\ref{sec:framework}). Sharing moves the first factor and reasoning the second. If RCI leaves the second factor unchanged, and more facts never lower accuracy, group accuracy is bounded by the accuracy of agents that have every fact available, and each generation's accuracy is predicted by its distribution of available facts alone. We test this on a chain that we train ourselves, so that we control the generations, the lineages and the control conditions. The chain uses Qwen3.5-4B \citep{qwen2026qwen35}, four agents, and low-rank adapters \citep{hu2022lora} on a single 16\,GB GPU. It has four generations in two independent lineages and 7{,}326 evaluation runs, 6{,}806 of them group discussions in which we track every private fact. Four findings follow.

\begin{figure}[t]
\centering
\includegraphics[width=\linewidth]{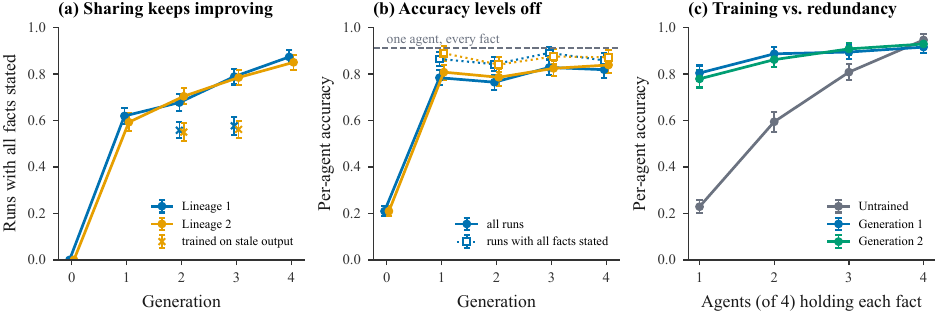}
\caption{What RCI changes (HiddenBench, four Qwen3.5-4B agents, free three-round discussion). (a) Share of runs in which every private fact is stated word for word; crosses are controls trained from the same parent on the untrained model's output. (b) Per-agent accuracy over all runs and over the runs of panel (a); the dashed line is one agent that is given every fact. (c) Accuracy when each private fact is held by one to four of the four agents. Points are means over the 65 questions (for the runs of panel (a), over the 60 to 62 questions that have such runs), and bars are standard errors over questions.}
\label{fig:main}
\end{figure}

\emph{Sharing improves in every generation, and accuracy levels off.} The share of runs in which every private fact is stated rises from 0 to 0.87 and 0.85 in the two lineages (Figure~\ref{fig:main}a). Accuracy rises from 0.21 to about 0.80 in the first generation and by only 0.03 over the next three (Figure~\ref{fig:main}b). An exact decomposition puts the contribution of sharing at $+0.07$ in both lineages and that of a better use of shared facts at $+0.006$ and $-0.011$.

\emph{One accuracy curve fits all generations.} An agent that has every private fact available is right 0.84 to 0.89 of the time in all eight trained models, and this accuracy is unchanged from \G{1} to \G{4} (paired by question, $+0.000 \pm 0.020$ and $-0.005 \pm 0.026$). A single curve per lineage reproduces the accuracy of every generation within 0.03 (Figure~\ref{fig:dose}). The resulting ceiling, 0.86 to 0.87, lies below the 0.92 of one agent that is handed every fact, because a fact read in a discussion is worth less than a fact handed over ($-0.08$ to $-0.09$).

\emph{RCI substitutes for redundancy.} We vary how many of the four agents hold each private fact. Trained agents with one holder per fact are as accurate as untrained agents with three (2.98 and 2.86 equivalent holders), and the gain from one generation of training shrinks from $+0.58$ with one holder to $-0.03 \pm 0.02$ with four (Figure~\ref{fig:main}c). A model with two steps, the arrival of a fact and its integration, predicts accuracy at the levels of redundancy on which it was not fitted. Training raises the arrival rate from 0.02 to about 0.9, and the model puts the use of an arrived fact at about four times in five.

\emph{Recursion needs the group's latest output.} A control that continues from the same parent for the same number of steps, but on turns sampled from the untrained model, loses sharing and ends 0.10 to 0.14 below the third generation in both lineages. Its agents also answer worse with every fact available, so stale training costs more than the sharing it undoes.

\citet{he2026rci} show that accuracy rises over generations and that the rise belongs to the group. This paper shows what the rise consists of and where it stops. Its first contribution is an exact decomposition of group accuracy into sharing and reasoning, with the ceiling that follows from it. Its second is a measurement of both factors inside the discussion, over four generations and two lineages. Its third is the redundancy dial, which prices training in copies of a fact, together with a model of transmission and integration. The paper also adds a stale-output control at two depths and a replication that needs one consumer GPU. For recursive self-improvement, the result is a measured case of a loop that compounds the behaviour its check rewards and is capped by the reasoning of its base model. Section~\ref{sec:background} gives the background, Section~\ref{sec:framework} the framework, Sections~\ref{sec:setup} and~\ref{sec:results} the experiments, and Sections~\ref{sec:discussion} and~\ref{sec:related} the discussion and the related work. Appendix~\ref{app:proofs} holds the proofs, Appendix~\ref{app:limits} the limits of the evidence and the experiments that would extend it, and the remaining appendices the full records.

\section{Background}
\label{sec:background}

\paragraph{Hidden-profile tasks.} A task is a decision among three options. Some facts are given to every member and favour a decoy; the remaining \emph{private} facts are split over the members and together favour another option. A member that reasons only from what it holds is led to the decoy, so majority voting over independent members is built to fail, and the group can work out the correct option only when private facts move between members. HiddenBench \citep{li2026hiddenbench} collects 65 such tasks; 58 of them have four private facts and 7 have three.

\paragraph{Recursive collective intelligence.} In the chain of \citet{he2026rci} that we follow, four copies of one model discuss a task for three rounds with a hint that facts are split. A protocol check verifies individual turns without an answer label: a first turn passes when it writes every private fact of its author and takes no stance. Generation $g{+}1$ is fine-tuned from generation $g$ on first turns that pass, sampled from generation $g$ itself, together with a smaller share of answer-submission turns of which only the call skeleton is trained. A control trains from the same parent with the same operator on turns sampled from the untrained model. \citet{he2026rci} run this chain for two generations with full-parameter fine-tuning, and run longer, gated sequences of four to six generations at 9B on three benchmarks. They grade a group against equally costly independent agents.

\paragraph{What is known and what is open.} Two observations of \citet{he2026rci} bear on what the trained agents have learned. In one lineage, the share of members whose first turn covers every private fact triples in the first generation. And after the first training step, a 9B member that plays alone with every fact is as accurate as before, so the gain does not come from members that solve the task better on their own. For untrained groups, \citet{li2026hiddenbench} likewise locate the failure in surfacing unshared facts, which agents can integrate once they are disclosed. These observations leave two questions open. The first is whether the use of facts \emph{inside} a discussion changes with training. An agent in a group is not handed a list of facts. It has to find them in the turns of three other agents, and the check that selects the training data rewards a behaviour in exactly those turns, in a model that later reads them. The second question is quantitative: how much of each generation's gain is owed to sharing, and where the gain stops. The answer decides how far RCI can go on a given base model.

\section{A Two-Factor Account of Group Accuracy}
\label{sec:framework}

This section writes group accuracy as a sum of products of two measurable factors, states the hypothesis that RCI moves only one of them, and derives what the hypothesis implies. Proofs are in Appendix~\ref{app:proofs}, where Table~\ref{tab:notation} lists the symbols.

\paragraph{Setting.} A task $\tau$ has $K$ private facts $H_\tau = \{h_0, \dots, h_{K-1}\}$ and is played by a group of $n = 4$ agents in seats $0, \dots, n-1$. Under the standard allocation, seat $j$ is given $O_j = \{h_i : i \equiv j \pmod n\}$. With redundancy $c \in \{1, \dots, n\}$ it is given $O_j^{(c)} = \{h_i : (j - i) \bmod n < c\}$, so that every fact has $c$ holders, $O^{(1)}_j = O_j$, and every seat holds $c$ facts when $K = n$. Generation $g$ is a model $\theta_g$. A run draws a task from the evaluation set and plays it with $n$ copies of $\theta_g$; it yields a discussion $D$ and a final answer per seat, and $Y_j \in \{0, 1\}$ says whether the agent in seat $j$ is right. Group accuracy is
\begin{equation}
A_g = \E\Big[\tfrac{1}{n} \textstyle\sum_{j} Y_j\Big],
\end{equation}
with the expectation over tasks and over sampling. Equivalently $A_g = \E[Y]$ for the agent in a seat drawn uniformly at random, independently of the run, and the rest of this section refers to that agent.

\paragraph{Run level.} Let $S = 1$ when every $h \in H_\tau$ is written in $D$ by some agent, and write $s_g = P(S{=}1)$, $\alpha_g = \E[Y \mid S{=}1]$ and $\beta_g = \E[Y \mid S{=}0]$. Then
\begin{equation}
A_g = s_g\,\alpha_g + (1 - s_g)\,\beta_g .
\label{eq:run}
\end{equation}
Here and below, a term whose probability is zero is dropped, since its conditional accuracy is not defined.

\paragraph{Agent level.} A run is a coarse unit, because an agent answers from the facts in its own context. Let $R_j$ be the private facts that agents other than $j$ wrote in a round before $j$'s last turn, and let
\begin{equation}
M_j = |O_j \cup R_j| \in \{0, \dots, K\}
\end{equation}
be the number of private facts \emph{available} to agent $j$, with $O_j^{(c)}$ in place of $O_j$ under redundancy $c$. For tasks with $K$ private facts, with $p_g(m) = P(M{=}m)$ and $a_g(m) = \E[Y \mid M{=}m]$,
\begin{equation}
A_g = \sum_{m=0}^{K} p_g(m)\,a_g(m) .
\label{eq:agent}
\end{equation}
Both factors are measured in the saved discussions. The distribution $p_g$ records how many facts reached the agent, and we call it \emph{sharing}. The curve $a_g$ records how often an agent with $m$ facts in front of it is right, and we call it \emph{reasoning}.

\paragraph{An exact split.} Equations~\ref{eq:run} and~\ref{eq:agent} have the same form, and one identity separates a change in accuracy of that form into a change of composition and a change of rates.

\begin{lemma}[Exact split]
\label{lem:split}
Let $Z$ be a discrete variable defined for the sampled agent, a function of its run and its seat, with $p_g(z) = P_g(Z{=}z)$ and $a_g(z) = \E_g[Y \mid Z{=}z]$. For two generations $g$ and $g'$ write $\Delta x = x_{g'} - x_g$ and $\bar x = (x_g + x_{g'})/2$. In a cell that only one of the two generations reaches, let both take that generation's value of $a$, and leave out a cell that neither reaches. Then
\begin{equation}
\Delta A = \sum_z \Delta p(z)\,\bar a(z) + \sum_z \bar p(z)\,\Delta a(z) .
\label{eq:split}
\end{equation}
For $Z = M$, with $T_g(m) = P_g(M \ge m)$, the first sum equals $\sum_{m=1}^{K} \Delta T(m)\,[\bar a(m) - \bar a(m{-}1)]$, whatever value $\bar a$ is given at a cell that neither generation reaches.
\end{lemma}

Equation~\ref{eq:split} is Kitagawa's symmetric decomposition of a difference between two rates into a composition component and a rate component, a standard tool of demography \citep[see][]{keiding2014standardization}. By the convention of the lemma, a cell that one of the two generations never reaches enters the first sum only. With $Z = S$ the lemma gives the run-level split
\begin{equation}
\Delta A = \underbrace{\Delta s\,(\bar\alpha - \bar\beta)}_{\text{sharing}} + \underbrace{\bar s\,\Delta\alpha}_{\text{use}} + \underbrace{(1 - \bar s)\,\Delta\beta}_{\text{incomplete}} ,
\label{eq:shift}
\end{equation}
in which the second term is the change in accuracy among the runs with every fact stated and the third the change among the runs with a fact missing, each weighted by the mean share of such runs. When neither generation has runs of one kind, the sharing term is zero and the term of that kind is dropped. With $Z = M$ the first sum of Equation~\ref{eq:split} is the part of the change that comes from the distribution $p$, the change due to sharing. The second sum is the part that comes from the curve $a$, the change due to reasoning.

\paragraph{The hypothesis and its consequences.} The two readings of RCI differ in the second sum.

\begin{hypothesis}[RCI changes sharing only]
\label{hyp:inv}
Within a lineage, and under the standard allocation, there is one curve $a$ such that $a_g(m) = a(m)$ for every trained generation $g \ge 1$ and every $m$ with $p_g(m) > 0$.
\end{hypothesis}

\begin{proposition}[Ceiling of sharing]
\label{prop:ceiling}
Let $a$ be non-decreasing, and let $g, g' \ge 1$. Under Hypothesis~\ref{hyp:inv}:
\begin{enumerate}
\item[(i)] $A_g \le a(K)$, with equality if and only if $a(m) = a(K)$ for every $m$ with $p_g(m) > 0$;
\item[(ii)] $A_{g'} - A_g = \sum_{m=1}^{K} [T_{g'}(m) - T_g(m)]\,[a(m) - a(m{-}1)]$, so that $A_{g'} \ge A_g$ whenever $p_{g'}$ first-order stochastically dominates $p_g$;
\item[(iii)] $a(K) - A_g = \sum_{m<K} p_g(m)\,[a(K) - a(m)] \le (1 - p_g(K))\,[a(K) - a(m_0)]$, where $m_0$ is the smallest $m$ with $p_g(m) > 0$.
\end{enumerate}
Without Hypothesis~\ref{hyp:inv}, for any model $g$ and any non-decreasing reference curve $a$:
\begin{enumerate}
\item[(iv)] $A_g - \sum_m p_g(m)\,a(m) = \sum_m p_g(m)\,[a_g(m) - a(m)]$. Hence, if $a_g(m) - a(m) \le \varepsilon$ wherever $p_g(m) > 0$, then $A_g \le a(K) + \varepsilon$.
\end{enumerate}
\end{proposition}

Part~(i) is the ceiling: when Hypothesis~\ref{hyp:inv} holds and more facts never lower accuracy, no number of generations lifts accuracy above $a(K)$. Part~(ii) says what a generation gains: the change in the share of agents that have at least $m$ facts, times the increment of the curve at $m$, summed over the thresholds $m$. Part~(iii) says how close a generation already is. Part~(iv) is the form in which we test the hypothesis, and the form in which the ceiling survives a small departure from it. The accuracy that the hypothesis predicts for a model from its own distribution of available facts is
\begin{equation}
\hat A_g = \sum_m p_g(m)\,a(m),
\label{eq:pred}
\end{equation}
and by~(iv) the error of this prediction, $e_g = A_g - \hat A_g$, is exactly the signed mean difference between the model's own curve and $a$, weighted by $p_g$. If the curves of later generations exceed $a$ by at most $\varepsilon$ at every $m$, their accuracy is at most $a(K) + \varepsilon$. The same bookkeeping extends part~(ii) to models that depart from the curve. For any two models $g$ and $g'$ and any curve $a$ on $\{0, \dots, K\}$,
\begin{equation}
A_{g'} - A_g = \sum_{m=1}^{K} [T_{g'}(m) - T_g(m)]\,[a(m) - a(m{-}1)] + (e_{g'} - e_g) ,
\label{eq:gain}
\end{equation}
so a change in accuracy is the change that the curve predicts from the change in sharing, plus the change in the prediction error. We test Hypothesis~\ref{hyp:inv} in two ways: directly, by comparing $a_g(K)$ across generations, and through Equation~\ref{eq:pred}.

\paragraph{Reference levels.} Let $\pi$ be the accuracy of the \emph{single informed agent}, one untrained agent that is handed all of $H_\tau$ and answers alone, and define the \emph{integration cost} $\delta = \pi - a(K)$. Whether $\delta$ is positive is an empirical matter, since discussion could in principle help an agent beyond what the facts give it. When $\delta \ge 0$, and under the conditions of Proposition~\ref{prop:ceiling}(i), the levels are ordered,
\begin{equation}
A_g \;\le\; a(K) \;=\; \pi - \delta \;\le\; \pi ,
\label{eq:chain}
\end{equation}
and the distance from a group to the single informed agent splits into unshared facts, $a(K) - A_g$, and integration, $\delta$.

\paragraph{Redundancy.} Let $A_g^{(c)}$ be the accuracy of generation $g$ when the whole group is given the allocation $O^{(c)}$, and let $f(c) = A_0^{(c)}$ be that of the untrained group. At $c = n$ every agent holds every fact by assignment, so $A_g^{(n)}$ measures accuracy at full information without conditioning on what a discussion happened to contain. The reading that RCI changes sharing only makes a further prediction here, which Hypothesis~\ref{hyp:inv} does not contain: $A_g^{(n)} = f(n)$, because with every fact held by everybody there is nothing to share, and training should not matter. We define the \emph{redundancy equivalent} $c^\ast_g$ of generation $g$ by
\begin{equation}
\tilde f(c^\ast_g) = A_g^{(1)},
\end{equation}
where $\tilde f$ interpolates $f$ linearly between integers. It is the number of holders per fact that the untrained group needs to match generation $g$ with one holder. It exists and is unique when $f(1) < \dots < f(n)$ and $f(1) \le A_g^{(1)} \le f(n)$.

\paragraph{Transmission and integration.} A model with two steps connects the dial to the curve $a$. Take $K = n$, so that an agent holds $c$ facts and lacks $K - c$. A fact that the agent lacks first has to \emph{arrive}, that is, become available to it. An arrived fact then has to be \emph{integrated}: it becomes usable with probability $\eta$, independently of the other facts and of which facts arrived. The facts an agent holds are usable. The model assumes that an agent with $u$ usable facts, held or integrated, is right with probability $f(u)$, whatever $c$ and $m$ are: it answers like an agent of the untrained group that holds $u$ facts. An agent that holds $c$ facts and has $m$ available is therefore right with probability $a^{(c)}(m; \eta)$. With $p^{(c)}(m)$ the probability that an agent of the generation in question has $m$ facts available under the allocation $O^{(c)}$, the model gives the group the accuracy $A^{(c)}$:
\begin{equation}
a^{(c)}(m; \eta) = \sum_{i=0}^{m-c} \tbinom{m-c}{i}\, \eta^{i} (1 - \eta)^{m-c-i} f(c{+}i),
\qquad
A^{(c)} = \sum_{m=c}^{K} p^{(c)}(m)\; a^{(c)}(m; \eta) .
\label{eq:model}
\end{equation}
The distribution $p^{(c)}$ of available facts is measured, which leaves the \emph{integration rate} $\eta$ as the only free parameter; $\eta = 1$ is the case in which a fact read equals a fact held. For the way arrival depends on $c$ we use the form of the information sampling model that Stasser and Titus proposed for human groups \citep[see][]{reimer2010decision}. A fact that an agent lacks arrives when at least one of its $c$ holders writes it in time. Each holder does so with the same probability $t$, independently of the other holders, so the fact arrives with probability $r_c = 1 - (1 - t)^c$. We speak of \emph{independent arrival} when, in addition, arrivals are independent across facts. The number of usable facts beyond the $c$ that are held is then binomial with parameters $K - c$ and $\eta\,r_c$.

\begin{proposition}[Transmission and integration]
\label{prop:model}
Let $f(1) < \dots < f(K)$.
\begin{enumerate}
\item[(i)] $a^{(c)}(m; \eta)$ is non-decreasing in $\eta$ and in $m$, with $a^{(c)}(m; 0) = f(c)$ and $a^{(c)}(m; 1) = f(m)$. If $p^{(c)}(m) > 0$ for some $m > c$, then $A^{(c)}$ is continuous and strictly increasing in $\eta$, from $f(c)$ at $\eta = 0$ to $\sum_m p^{(c)}(m)\,f(m)$ at $\eta = 1$, so an accuracy between these two values determines $\eta$.
\item[(ii)] When every fact arrives, accuracy is $a^{(c)}(K; \eta) = \E\, f\big(c + \mathrm{Bin}(K{-}c, \eta)\big) \le f(K)$, with equality if and only if $\eta = 1$ or $c = K$.
\item[(iii)] Under independent arrival, $A^{(c)} = \E\, f\big(c + \mathrm{Bin}(K{-}c, \eta\,r_c)\big)$ depends on $(t, \eta)$ only through $\eta\,r_c$, and for $c < K$ it identifies $\eta\,r_c$. At $c = 1$ this is the product $q = t\eta$: accuracy identifies $q$, the arrival rate identifies $t$, and $\eta = q / t$ when $t > 0$.
\item[(iv)] For $1 < c < K$, $t > 0$ and $0 < \eta < 1$, we have $1 - (1 - t\eta)^c > \eta\,[1 - (1 - t)^c]$. Take a model that treats a fact read as a fact held, in which each holder transmits a fact with one probability $q$, independently across holders and facts, and the two-step model with independent arrival, both fitted to the same accuracy at $c = 1$. The first then predicts a higher accuracy at every intermediate $c$.
\end{enumerate}
\end{proposition}

Part~(i) makes the fit of $\eta$ well defined. Take the measured distribution $p^{(c)}$, and suppose that some agents have more facts available than they hold. The accuracy of a generation then determines $\eta$ whenever it lies between $f(c)$ and the accuracy that the generation would have if a fact read equalled a fact held. Part~(ii) is the ceiling of sharing inside the model: transmission, however good, leaves at least the gap $f(K) - a^{(c)}(K; \eta)$, which for a given $f$ and $c$ depends on $\eta$ alone. Parts~(iii) and~(iv) say what an account with transmission only gets wrong if the two-step model is right, and in which direction. Its fitted rate $q = t\eta$ falls below the arrival rate $t$ whenever $t > 0$ and $\eta < 1$. Under the conditions of part~(iv) it also overstates the gain from one holder to any intermediate number. It gives every further holder a new chance to make a missing fact usable, whereas in the two-step model further holders only help the fact arrive, and an arrived fact is integrated once, with probability $\eta$.

\paragraph{What the comparisons identify.} $M$ is observed, not assigned, and the pooled $a_g(m)$ averages over the tasks that put agents in cell $m$, a mix that changes with $g$. Let $a_g(m, \tau)$ and $p_g(m \mid \tau)$ be the same quantities on task $\tau$, and take averages and the covariance over the tasks on which agents of generation $g$ reach the cell $M = K$. When $p_g(K) > 0$,
\begin{equation}
a_g(K) - \E_\tau\big[a_g(K, \tau)\big] = \frac{\mathrm{Cov}_\tau\big(p_g(K \mid \tau),\, a_g(K, \tau)\big)}{\E_\tau\big[p_g(K \mid \tau)\big]}
\label{eq:cov}
\end{equation}
(Appendix~\ref{app:proofs}): the pooled value exceeds the task average when the tasks whose facts are shared most are also the easiest with full information. Three features of the design guard the results against this mix. Contrasts between generations at fixed $m$ are paired by task. Comparisons with the single informed agent are paired by task at the run level. At the agent level both sides are taken on the questions with four private facts, and Equation~\ref{eq:cov} measures what the mix adds to the pooled value (at most 0.02; Appendix~\ref{app:missing}). And the redundancy dial \emph{assigns} the number of facts an agent holds, which gives an interventional counterpart to the observational curve.

\section{Experimental Setup}
\label{sec:setup}

\paragraph{Model and protocol.} All agents are Qwen3.5-4B, served with vLLM \citep{kwon2023vllm}. A group has four agents. In each of three rounds every agent sees the other agents' previous turns and writes one turn; it may submit an answer with a confidence and may revise it. We use the official implementation of \citet{he2026rci} for the protocol, the prompts and the turn check, with a context limit of 40{,}960 tokens.

\paragraph{Tasks.} Training tasks must not come from the evaluation set, so, like \citet{he2026rci}, we generate them. We run their SplitBench generator with Qwen3.5-4B as the writer, in place of their 27B writer, so that the whole pipeline fits one 16\,GB GPU. A candidate is admitted by the behaviour of independent agents: agents with every fact agree, agents with only the shared facts are misled, and agents with their own facts mostly fail. Of 197 valid hidden-profile candidates, 109 are admitted. A companion set, in which the shared facts favour the correct option, admits 165 of 194. A hash of the task id splits the admitted tasks into 197 training tasks (78 hidden-profile and 119 companion tasks) and a held-out set. We evaluate on the 65 HiddenBench tasks, which are written by other authors and never used for training, and on the 31 held-out hidden-profile tasks of our SplitBench. Appendix~\ref{app:tasks} records the generation and admission of the tasks.

\paragraph{The chain.} \G{0} is the untrained model. To build the next generation, the operator of the 4B chain in the official repository takes 788 first-turn contexts on the training tasks from the untrained model's discussions, which are the same for every generation. The current generation writes four first turns in each context, and the operator keeps those that pass the check. The current generation also plays the 197 training tasks with two seeds, and these discussions supply the answer-submission rows. The repository defines this chain up to \G{2}; we apply the \G{2} recipe twice more to obtain \G{3} and \G{4}. No generation is selected or gated on an evaluation.

\begin{table}[t]
\caption{Training records. The check is applied to four sampled first turns in each of 788 contexts on the training tasks. Trained tokens: tokens of first-turn rows that enter the loss. Loss: mean of the logged batches in the first 20 and the last 40 of 240 steps (Figure~\ref{fig:loss} shows the course of the loss). The stale control uses its rows twice, for the controls of \G{2} and of \G{3}.}
\label{tab:training}
\centering
\small
\begin{tabular}{@{}l c cc cc c cc@{}}
\toprule
 & Turns & \multicolumn{2}{c}{First turns passing the check} & \multicolumn{2}{c}{Training rows} & Trained & \multicolumn{2}{c}{Loss} \\
\cmidrule(lr){3-4} \cmidrule(lr){5-6} \cmidrule(l){8-9}
Model trained & from & passed / sampled & rate & first turn & answer & tokens (k) & start & end \\
\midrule
$G_1$, lineage 1 & $G_0$ & 279 / 3,152 & .088 & 478 & 159 & 378 & .97 & .24 \\
$G_1$, lineage 2 & $G_0$ & 335 / 3,152 & .106 & 566 & 189 & 498 & .42 & .53 \\
$G_2$, lineage 1 & $G_1$ & 2,923 / 3,152 & .927 & 1,560 & 520 & 627 & .34 & .38 \\
$G_2$, lineage 2 & $G_1$ & 2,903 / 3,152 & .921 & 1,560 & 520 & 647 & .41 & .22 \\
$G_3$, lineage 1 & $G_2$ & 3,044 / 3,152 & .966 & 1,560 & 520 & 457 & .32 & .29 \\
$G_3$, lineage 2 & $G_2$ & 3,035 / 3,152 & .963 & 1,560 & 520 & 471 & .30 & .17 \\
$G_4$, lineage 1 & $G_3$ & 3,083 / 3,152 & .978 & 1,560 & 520 & 360 & .22 & .27 \\
$G_4$, lineage 2 & $G_3$ & 3,087 / 3,152 & .979 & 1,560 & 520 & 373 & .23 & .16 \\
Stale control, lineage 1 & $G_0$ & 297 / 3,152 & .094 & 502 & 167 & 359 & .86 & .53 \\
Stale control, lineage 2 & $G_0$ & 328 / 3,152 & .104 & 570 & 190 & 443 & .50 & .47 \\
\bottomrule
\end{tabular}
\end{table}

\paragraph{Training.} We replace full-parameter fine-tuning on four GPUs by low-rank adaptation \citep{hu2022lora} on one. Adapters of rank 16 ($\alpha = 32$) are attached to all linear layers of the text decoder, which gives 32.5M trainable parameters. They are trained for 240 steps of batch 8 with a peak learning rate of $10^{-4}$ and then merged into the weights, so that each generation is an ordinary checkpoint and the next generation starts from it. Hyperparameters were set once (Appendix~\ref{app:repro}). One generation, with its evaluation, takes about 2.5 hours on an RTX~4080. Table~\ref{tab:training} gives the training data of each generation and of the stale controls.

\paragraph{Lineages.} We run the whole chain twice. The second lineage re-draws the \G{1} rows and uses a different training seed, so the two lineages share only the untrained model, its discussions of the training tasks, and the tasks.

\paragraph{Stale-output control.} For \G{2} and for \G{3} we train a control from the same parent for the same 240 steps on rows built from the untrained model's turns (669 and 760 rows in the two lineages). Since the control sees fewer rows than \G{2}, we also train a \G{2} on a random 669 of its 2{,}080 rows.

\paragraph{Redundancy dial.} We evaluate the allocation $O^{(c)}$ of Section~\ref{sec:framework} for $c \in \{1,2,3,4\}$ on the untrained model and on \G{1} and \G{2} of the first lineage. At $c = 1$ this is the standard split, and at $c = 4$ every agent holds every fact. No model is trained with $c > 1$.

\paragraph{Baselines.} Two single-agent references use the same model without discussion: the single informed agent, which is given every fact and whose accuracy is $\pi$, and an agent given only the facts of one seat. A third reference is an inference-time remedy from the official repository, in which untrained agents are given a tool that posts facts copied word for word to a shared store (two rounds).

\paragraph{Measures.} \emph{Accuracy} is the estimate of $A_g$: the mean over the four agents of whether the agent's final answer is correct. We also report whether the most frequent answer of the group is correct (\emph{plurality}; a tie counts as wrong) and whether any agent is. A run has \emph{all facts stated} ($S = 1$) when every private fact appears word for word, after lower-casing and removal of punctuation, in the turns the agents wrote. The number of \emph{available} facts $M_j$ is computed with the same word-for-word criterion from the facts given to agent $j$ and the turns other agents wrote in earlier rounds. Appendices~\ref{app:soft} and~\ref{app:missing} repeat the analysis with a paraphrase-tolerant criterion.

\paragraph{Statistics.} Every model of the chain is evaluated with seeds 6 to 9, that is, 260 runs and 1{,}040 agent answers on HiddenBench; the dial uses seeds 6 and 7, and the three baselines use seeds 0 to 3. We call an evaluation task a question. The unit of analysis is the question: we average a question over its seeds, report means with standard errors over questions, and pair differences by question. Quantities that are ratios of pooled counts (the decompositions, the predictions of Equation~\ref{eq:pred} and the model fits) carry 95\% intervals from a bootstrap over questions. These are percentile intervals over 2{,}000 resamples (500 for Table~\ref{tab:reweight}), each of which keeps every record of a drawn question and re-estimates every fitted quantity. A paired difference in accuracy between two trained generations has a standard error of 0.015 to 0.022 on HiddenBench, so a two-sided test at the 5\% level detects a difference of 0.04 to 0.06 with 80\% power. Curves $a(m)$ are estimated on the 58 questions with four private facts, where $M$ ranges over the same values for every agent; Appendix~\ref{app:nfacts} treats the seven questions with three.

\begin{table}[t]
\caption{HiddenBench, four agents, three rounds. Accuracy: per-agent accuracy. Plurality, Any: the most frequent answer of the group, or at least one agent, is correct. Shared: runs with every private fact stated. Tokens: thousand tokens per run, prompts and completions together (per agent for the single-agent rows). Trained generations show lineage 1 / lineage 2. Standard errors are at most 0.04 for the first four columns; Appendix~\ref{app:full} gives them for every model of the chain.}
\label{tab:chain}
\centering
\small
\begin{tabular}{@{}lccccc@{}}
\toprule
 & Accuracy & Plurality & Any & Shared & Tokens (k) \\
\midrule
One agent, every fact & .911 & -- & -- & -- & 2.5 \\
One agent, own facts only & .162 & -- & -- & -- & 2.1 \\
\midrule
Untrained ($G_0$) & .210 & .146 & .473 & .000 & 31.9 \\
$G_1$ & .784 / .808 & .785 / .823 & .915 / .900 & .619 / .592 & 50.5 / 66.3 \\
$G_2$ & .764 / .786 & .777 / .788 & .912 / .900 & .677 / .704 & 26.4 / 27.1 \\
$G_3$ & .828 / .824 & .815 / .835 & .938 / .938 & .788 / .785 & 25.4 / 26.1 \\
$G_4$ & .818 / .838 & .823 / .862 & .912 / .942 & .873 / .850 & 24.2 / 24.2 \\
\bottomrule
\end{tabular}
\end{table}

\section{Results}
\label{sec:results}

The results follow the order of the framework. Section~\ref{sec:replication} establishes the chain. Sections~\ref{sec:plateau} and~\ref{sec:curve} apply the run-level and the agent-level identity. Section~\ref{sec:errors} locates the errors that remain, Section~\ref{sec:dial} turns to the redundancy dial and the model, Section~\ref{sec:stale} to the stale-output control, and Section~\ref{sec:splitbench} to tasks from the training distribution.

\subsection{The RCI chain replicates with adapters on one GPU}
\label{sec:replication}

Table~\ref{tab:chain} gives the chain on HiddenBench. Untrained groups are barely better than an agent that sees only its own facts (0.210 against 0.162) and far below the single informed agent (0.911). One generation of training on verified turns lifts per-agent accuracy to 0.784 and 0.808 in the two lineages, a paired gain of $+0.574 \pm 0.033$ and $+0.598 \pm 0.031$. The gain holds on tasks that the model never trained on and that other authors wrote, as \citet{he2026rci} report for full-parameter training. It is also well above the inference-time remedy: untrained agents with the fact-posting tool reach $0.541 \pm 0.032$, and \G{1} is $+0.242 \pm 0.026$ and $+0.266 \pm 0.028$ above them.

Unanimous error nearly disappears. In 21\% of untrained runs all four agents give the same wrong answer, the signature of a hidden profile; after training this happens in 3 to 8\% of runs (Appendix~\ref{app:outcomes}). The spread over evaluation seeds is small against the effects we discuss: the standard deviation of accuracy over the four seeds is 0.01 to 0.05 (Appendix~\ref{app:seeds}).

\begin{figure}[t]
\centering
\includegraphics[width=\linewidth]{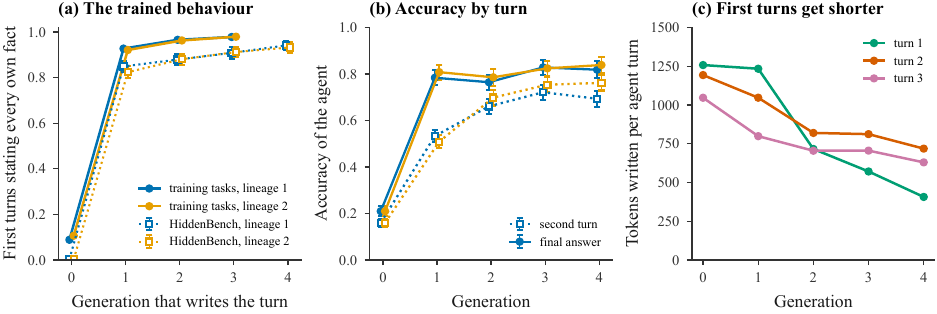}
\caption{The behaviour that is trained and what follows it. (a) First turns that state every private fact of their author. On the training tasks: the share that passes the protocol check, which selects the training data of the next generation and also requires that the turn takes no stance. On HiddenBench: the share that states them word for word, among agents that hold a private fact. (b) Accuracy of the answers given at the second turn and of the final answers (an agent without an answer at the second turn counts as wrong). (c) Tokens written per agent in each turn, average of the two lineages.}
\label{fig:records}
\end{figure}

\paragraph{What is trained.} Figure~\ref{fig:records}a follows the trained behaviour itself. On the training tasks 9 to 11\% of the untrained model's first turns pass the check; after one generation 92 to 93\% pass, and 98\% of the turns that train \G{4} do (Table~\ref{tab:training}). The behaviour transfers to HiddenBench at a slightly lower level. There, 0.3\% of untrained first turns state every private fact of their author, against about 84, 88, 91 and 94\% over the four generations. The share of first turns that already submit an answer falls from 99\% to 0.1\% (Appendix~\ref{app:rounds}; Appendix~\ref{app:example} quotes one first turn before and after training). Almost all sharing happens in the first round: the share of private facts on the table after the first round (0.82 to 0.85 at \G{1}, 0.93 to 0.94 at \G{4}) grows by less than 0.01 in the two later rounds.

\paragraph{Cost.} Later generations change the cost more than the accuracy. \G{1} has long discussions (50 and 66 thousand tokens per run, prompts and completions together), \G{2} halves them (26 and 27 thousand), and \G{4} uses 24 thousand in both lineages, fewer than the untrained group. The saving is mostly in the first turn, which shrinks from about 1{,}250 to about 400 tokens as agents stop deliberating and list their facts (Figure~\ref{fig:records}c). The two lineages differ widely at \G{1} and agree closely from \G{2} on.

\subsection{Sharing keeps improving; accuracy levels off}
\label{sec:plateau}

Figure~\ref{fig:main}a shows the share of runs in which every private fact is stated, $s_g$. It is zero for the untrained model, which discusses conclusions and almost never quotes a fact. It then rises in every generation of both lineages: 0.62, 0.68, 0.79, 0.87 in the first and 0.59, 0.70, 0.78, 0.85 in the second. From \G{1} to \G{4} the paired gain is $+0.254 \pm 0.034$ and $+0.258 \pm 0.036$.

Accuracy does not follow (Figure~\ref{fig:main}b). Over the same three generations it gains $+0.035 \pm 0.020$ and $+0.031 \pm 0.021$. \G{2} is slightly below \G{1}, \G{3} is above \G{2} by $+0.063 \pm 0.016$ and $+0.038 \pm 0.015$, and \G{4} equals \G{3} within error (Appendix~\ref{app:steps} gives every step).

\begin{table}[t]
\caption{The quantities of Equation~\ref{eq:run} on HiddenBench. $s_g$: share of runs with every private fact stated. $\alpha_g$, $\beta_g$: per-agent accuracy in those runs and in the remaining runs, as means over the questions that have such runs; Equation~\ref{eq:run} is exact for the values pooled over runs, which Table~\ref{tab:shift} uses. Solo: accuracy $\pi$ of the single informed agent, averaged over the questions that enter $\alpha_g$. Gap: $\alpha_g$ minus Solo, paired by question, with its standard error; it is the run-level counterpart of $-\delta$.}
\label{tab:integration}
\centering
\small
\begin{tabular}{@{}l ccccc c ccccc@{}}
\toprule
 & \multicolumn{5}{c}{Lineage 1} & & \multicolumn{5}{c}{Lineage 2} \\
\cmidrule{2-6} \cmidrule{8-12}
 & $s_g$ & $\alpha_g$ & $\beta_g$ & Solo & Gap & & $s_g$ & $\alpha_g$ & $\beta_g$ & Solo & Gap \\
\midrule
$G_1$ & .619 & .865 & .700 & .919 & $-.054_{\pm .020}$ &  & .592 & .889 & .714 & .932 & $-.043_{\pm .025}$ \\
$G_2$ & .677 & .842 & .628 & .921 & $-.080_{\pm .019}$ &  & .704 & .840 & .693 & .921 & $-.081_{\pm .020}$ \\
$G_3$ & .788 & .890 & .691 & .921 & $-.031_{\pm .014}$ &  & .785 & .875 & .716 & .921 & $-.046_{\pm .018}$ \\
$G_4$ & .873 & .858 & .590 & .921 & $-.063_{\pm .019}$ &  & .850 & .872 & .703 & .921 & $-.050_{\pm .020}$ \\
\bottomrule
\end{tabular}
\end{table}

Table~\ref{tab:integration} gives the quantities of Equation~\ref{eq:run}, with the two accuracies averaged over questions. When every fact has been stated, per-agent accuracy is between 0.84 and 0.89 in all eight trained models, with no trend over generations. Runs with a missing fact are much worse (0.59 to 0.72). More sharing therefore moves runs from the second group to the first.

\begin{table}[t]
\caption{Exact split of the change in accuracy from \G{1} to \G{4} into the three terms of Equation~\ref{eq:shift}, pooled over runs, with 95\% bootstrap intervals over questions. Appendix~\ref{app:decomp} gives every pair of consecutive trained generations and the agent-level split.}
\label{tab:shift}
\centering
\small
\begin{tabular}{@{}l cc cc@{}}
\toprule
 & \multicolumn{2}{c}{Lineage 1} & \multicolumn{2}{c}{Lineage 2} \\
\midrule
$\Delta A$ & $+.035$ &  & $+.031$ &  \\
\midrule
Sharing & $+.069$ & {\scriptsize[$+.032$, $+.107$]} & $+.068$ & {\scriptsize[$+.032$, $+.103$]} \\
Use & $+.006$ & {\scriptsize[$-.022$, $+.033$]} & $-.011$ & {\scriptsize[$-.041$, $+.019$]} \\
Incomplete & $-.040$ & {\scriptsize[$-.082$, $+.002$]} & $-.025$ & {\scriptsize[$-.059$, $+.013$]} \\
\bottomrule
\end{tabular}
\end{table}

Equation~\ref{eq:shift} turns this into numbers (Table~\ref{tab:shift}). From \G{1} to \G{4} the sharing term is $+0.069$ and $+0.068$, with intervals that exclude zero. The term for the use of shared facts is $+0.006$ and $-0.011$: three generations of RCI did not change what agents do once the facts are stated. The third term is negative because the runs that still miss a fact at \G{4} are a harder remainder. Pooled over runs, their accuracy is 0.159 and 0.091 below that of the runs that miss a fact at \G{1}. The split of Lemma~\ref{lem:split} over questions attributes 0.154 and 0.080 of this fall to the change in the mix of questions. On their questions the single informed agent is right 0.82 and 0.81 of the time, against 0.90 and 0.88 on the questions of the incomplete runs of \G{1}. In the first lineage they also miss more. The share that misses two or more facts rises from 26 to 42\%, and such runs are answered correctly 22 to 50\% of the time, against 64 to 78\% for runs that miss one (Appendix~\ref{app:missing}). The net gain is small because \G{1} already shares in most runs and because a run with one fact missing is often still answered correctly.

The runs with every fact stated are a selected set of questions, so we compare them with the single informed agent on the same questions. The group is below the single agent by 0.03 to 0.08 in every generation, and the gap is as large at \G{4} ($-0.063 \pm 0.019$, $-0.050 \pm 0.020$) as at \G{1} ($-0.054 \pm 0.020$, $-0.043 \pm 0.025$). At the run level the integration cost is therefore positive, and RCI does not reduce it.

\subsection{One accuracy curve for all generations}
\label{sec:curve}

\begin{figure}[t]
\centering
\includegraphics[width=\linewidth]{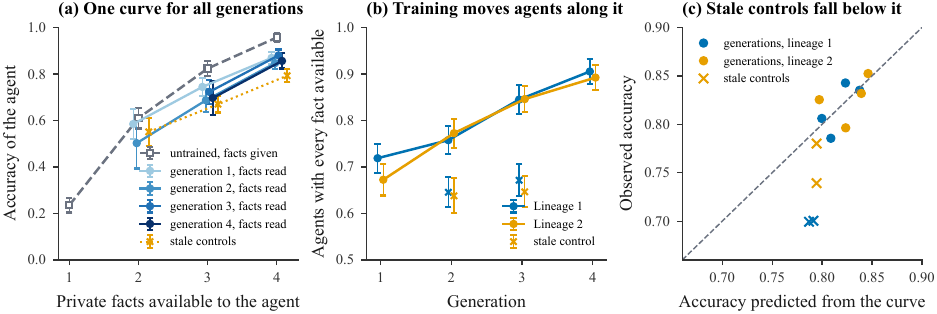}
\caption{Test of Hypothesis~\ref{hyp:inv} at the level of the agent (58 questions with four private facts). (a) Accuracy of an agent by the number $m$ of private facts available to it, for $m \ge 2$, as a mean over questions with the two lineages pooled; the dashed curve is the untrained model when $m$ facts are given to the agent by the redundancy dial. (b) Share $p_g(4)$ of agents with every fact available. (c) Observed accuracy against the accuracy predicted by Equation~\ref{eq:pred} from the model's own $p_g$ and one curve per lineage pooled over \G{1} to \G{4}. Bars are standard errors over questions; cells with fewer than 40 agents are not drawn.}
\label{fig:dose}
\end{figure}

The run-level split is coarse: a run in which every fact is stated may contain an agent that answered before reading it, and a run with a missing fact contains agents that hold that very fact. Equation~\ref{eq:agent} removes both problems by counting, for every agent, the private facts available to it before its last turn. Figure~\ref{fig:dose} and Table~\ref{tab:reweight} give the result.

\begin{table}[t]
\caption{Hypothesis~\ref{hyp:inv} at the level of the agent (questions with four private facts). $p_g(4)$: share of agents with every private fact available before their last turn. $a_g(4)$: their accuracy. Predicted: Equation~\ref{eq:pred} with the model's own $p_g$ and the curve $a$ of its lineage pooled over \G{1} to \G{4} (lineage 1: $a(1), \dots, a(4) = .20, .46, .72, .86$; lineage 2: $.38, .49, .73, .87$). Intervals: bootstrap over questions, with the curve re-estimated in every resample.}
\label{tab:reweight}
\centering
\small
\begin{tabular}{@{}l cc ccc c@{}}
\toprule
 & $p_g(4)$ & $a_g(4)$ & Observed $A_g$ & Predicted & Obs.\ $-$ pred. & 95\% interval \\
\midrule
$G_1$, lineage 1 & .72 & .856 & .806 & .800 & $+.006$ & [$-.015$, $+.031$] \\
$G_2$, lineage 1 & .76 & .845 & .786 & .809 & $-.023$ & [$-.046$, $-.002$] \\
$G_3$, lineage 1 & .84 & .890 & .843 & .823 & $+.019$ & [$-.001$, $+.041$] \\
$G_4$, lineage 1 & .91 & .861 & .835 & .838 & $-.002$ & [$-.031$, $+.021$] \\
\cmidrule{1-7}
Stale control of $G_2$, lineage 1 & .65 & .756 & .699 & .787 & $-.088$ & [$-.139$, $-.047$] \\
Stale control of $G_3$, lineage 1 & .67 & .775 & .700 & .791 & $-.091$ & [$-.128$, $-.052$] \\
$G_2$ on 669 rows, lineage 1 & .81 & .877 & .818 & .818 & $+.000$ & [$-.027$, $+.028$] \\
\midrule
$G_1$, lineage 2 & .67 & .889 & .825 & .797 & $+.028$ & [$+.001$, $+.054$] \\
$G_2$, lineage 2 & .77 & .851 & .796 & .824 & $-.027$ & [$-.050$, $-.006$] \\
$G_3$, lineage 2 & .85 & .866 & .832 & .839 & $-.007$ & [$-.025$, $+.011$] \\
$G_4$, lineage 2 & .89 & .877 & .852 & .846 & $+.006$ & [$-.015$, $+.029$] \\
\cmidrule{1-7}
Stale control of $G_2$, lineage 2 & .64 & .840 & .780 & .794 & $-.014$ & [$-.062$, $+.043$] \\
Stale control of $G_3$, lineage 2 & .65 & .793 & .739 & .794 & $-.055$ & [$-.090$, $-.023$] \\
\bottomrule
\end{tabular}
\end{table}

\paragraph{The curve does not move.} The accuracy of an agent with all four facts available, $a_g(4)$, is 0.856, 0.845, 0.890 and 0.861 over the four generations of the first lineage and 0.889, 0.851, 0.866 and 0.877 in the second. Paired by question on the 56 questions that reach this cell in both generations, so that the mix of questions cannot drive the comparison, \G{4} minus \G{1} is $+0.000 \pm 0.020$ and $-0.005 \pm 0.026$. Averaging over questions in place of pooling over agents changes $a_g(4)$ by at most 0.02 in any trained model (Appendix~\ref{app:missing}). With three facts available accuracy is 0.68 to 0.76 in every generation; the cells with one or two facts hold few agents (Appendix~\ref{app:missing}).

\paragraph{The distribution moves.} What changes is how many agents are in the top cell: $p_g(4)$ rises from 0.72 to 0.91 and from 0.67 to 0.89 (Figure~\ref{fig:dose}b). The mean number of available facts rises from 3.63 to 3.86 and from 3.54 to 3.84 of four.

\paragraph{The prediction holds.} With one curve per lineage, Equation~\ref{eq:pred} reproduces the accuracy of the eight trained generations with errors between $-0.027$ and $+0.028$ (Table~\ref{tab:reweight}). By Proposition~\ref{prop:ceiling}(iv) these errors are the signed mean differences between each generation's curve and the common one, weighted by $p_g$. They are small against the range of accuracies that the curve spans, and they do not grow with the generation. When the curve is estimated on the other three generations of the lineage, it predicts the generation that was left out with errors between $-0.037$ and $+0.043$ (Appendix~\ref{app:missing}). The prediction is as close for a \G{2} trained on a third of its rows ($+0.000$). The exact split of Lemma~\ref{lem:split} at the agent level agrees. From \G{1} to \G{4} the sharing term is $+0.035$ and $+0.049$, with intervals that exclude zero, and the reasoning term is $-0.006$ and $-0.022$, with intervals that include it (Appendix~\ref{app:decomp}).

\paragraph{The bound.} Under Hypothesis~\ref{hyp:inv}, Proposition~\ref{prop:ceiling}(i) bounds accuracy under continued RCI by $a(4)$, which is 0.864 and 0.870 in the two lineages on these questions. The single informed agent reaches 0.92 on the 58 questions, so the integration cost is $\delta = 0.055$ and $0.049$, with bootstrap intervals that exclude zero, and the levels are ordered as in Equation~\ref{eq:chain}. The untrained group in which every agent holds every fact reaches 0.96. \G{4} is already within $a(4) - A_4 = 0.029$ and $0.018$ of the bound, and under the hypothesis further generations of the same procedure can add at most this much. Part~(iii) says where the distance comes from: 9 and 11\% of its agents still lack a fact, and their accuracy is lower by 0.14 or more. Its sum over these agents is 0.026 and 0.024, and it differs from the observed distance by the prediction error of \G{4}.

\subsection{Where the remaining errors are}
\label{sec:errors}

\begin{figure}[t]
\centering
\includegraphics[width=0.92\linewidth]{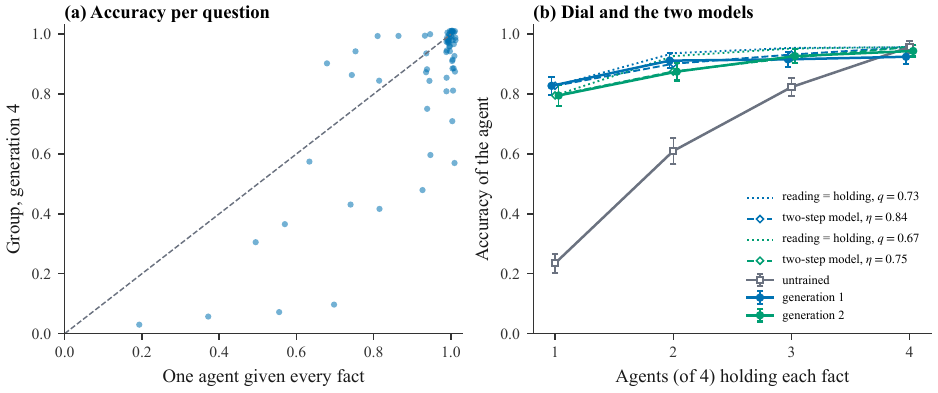}
\caption{(a) Per-question accuracy of the group at \G{4} (mean of the two lineages) against one agent that is given every fact; points are jittered. (b) The redundancy dial on the questions with four private facts, with two models that are each fitted at one holder per fact. Dotted lines: a fact read equals a fact held, with one probability $q$ per holder. Dashed lines: the two-step model of Equation~\ref{eq:model}, with the arrival of facts as measured and the integration rate $\eta$. Bars are standard errors over questions.}
\label{fig:questions}
\end{figure}

\paragraph{On questions the informed agent also fails.} Errors at \G{4} are concentrated: the ten worst of the 65 questions carry 67 and 68\% of all errors, and four questions are answered correctly at most a quarter of the time in both lineages. On these four the single informed agent is right 19, 38, 56 and 69\% of the time. Across questions, group accuracy at \G{4} correlates at 0.79 and 0.76 with the accuracy of the single informed agent (against 0.23 for the untrained group), and at 0.82 between the two lineages (Figure~\ref{fig:questions}a, Appendix~\ref{app:questions}). After RCI, the questions a group gets wrong are largely the questions its base model gets wrong with all the facts. The wrong answers are also of the same kind as before training: 62 to 78\% of them are the decoy that the shared facts favour (Appendix~\ref{app:wrong}).

\paragraph{A fact read is worth less than a fact given.} The dial lets us compare, in the same trained model, agents that were \emph{given} all four facts ($c = 4$) with agents that hold one and \emph{read} the other three ($c = 1$, $M = 4$). Paired by question, the readers are below by $0.080 \pm 0.021$ at \G{1} and $0.094 \pm 0.024$ at \G{2}. Figure~\ref{fig:dose}a shows a similar distance between the untrained curve for facts given and the trained curves for facts read, at three and at four facts. This is the cost of reading three facts instead of being handed them, measured within one trained model. The facts arrive scattered over three other agents' turns, each of which also repeats the shared facts, and the agent uses them less well than a list in its own prompt.

\paragraph{The later rounds add correct answers, not facts.} After training, agents state facts in their first turn and answer from the second. Accuracy at the second turn is 0.51 to 0.76 and the final answers reach 0.76 to 0.84 (Figure~\ref{fig:records}b), although hardly any fact is added after the first round. Between the second turn and the end, 10 to 33\% of agents move to the correct answer and 3 to 5\% move away from it. Once agents see each other's tentative answers, many more of them correct a wrong or missing answer than give up a right one.

\paragraph{Confidence.} Higher stated confidence goes with correct answers only after training. Untrained agents give 0.78 to wrong answers and 0.74 to right ones. Trained agents give 0.77 to 0.79 to right answers and 0.70 to 0.74 to wrong ones, and answers with confidence of at least 0.8 are right 80 to 90\% of the time, against 46 to 59\% for the rest (Appendix~\ref{app:confidence}).

\subsection{RCI is worth two extra copies of each fact}
\label{sec:dial}

If RCI teaches sharing, its value should depend on how much there is to share. The redundancy dial tests this by assignment (Figure~\ref{fig:main}c, Table~\ref{tab:dial}).

\begin{table}[t]
\caption{Redundancy dial on HiddenBench (lineage 1, seeds 6 and 7): per-agent accuracy $A_g^{(c)}$, and the paired gain of trained over untrained agents. Models are trained only with one holder per fact.}
\label{tab:dial}
\centering
\small
\begin{tabular}{@{}lcccc@{}}
\toprule
 & \multicolumn{4}{c}{Agents holding each private fact ($c$)} \\
 & 1 & 2 & 3 & 4 \\
\midrule
$G_0$ & .229$_{\pm .028}$ & .594$_{\pm .043}$ & .808$_{\pm .033}$ & .946$_{\pm .024}$ \\
$G_1$ & .804$_{\pm .032}$ & .887$_{\pm .031}$ & .894$_{\pm .030}$ & .915$_{\pm .026}$ \\
$G_2$ & .779$_{\pm .037}$ & .862$_{\pm .031}$ & .908$_{\pm .027}$ & .929$_{\pm .023}$ \\
\midrule
$G_1 - G_0$ & $+.575_{\pm .037}$ & $+.292_{\pm .041}$ & $+.087_{\pm .026}$ & $-.031_{\pm .021}$ \\
$G_2 - G_0$ & $+.550_{\pm .040}$ & $+.267_{\pm .037}$ & $+.100_{\pm .024}$ & $-.017_{\pm .019}$ \\
\bottomrule
\end{tabular}
\end{table}

For untrained agents accuracy is governed by redundancy: $f(c)$ is 0.23 with one holder per fact, 0.59 with two, 0.81 with three and 0.95 when every agent holds everything. Untrained agents hardly exchange facts, so an agent is right roughly when it was handed enough of them. Trained agents depend on redundancy far less: \G{1} moves from 0.80 to 0.92 across the dial.

\paragraph{Redundancy equivalent.} Trained agents with one holder per fact match untrained agents with three (\G{1}: $-0.004 \pm 0.028$; \G{2}: $-0.029 \pm 0.027$) and are well above untrained agents with two ($+0.210 \pm 0.036$, $+0.185 \pm 0.039$). The redundancy equivalent is $c^\ast_1 = 2.98$ (95\% interval 2.76 to 3.31) and $c^\ast_2 = 2.86$ (2.61 to 3.14). In this sense one generation of RCI is worth two extra copies of every private fact.

\paragraph{Nothing to share, nothing gained.} The gain of \G{1} over the untrained group falls from $+0.575$ at one holder to $+0.292$, $+0.087$ and $-0.031 \pm 0.021$ at four, and that of \G{2} from $+0.550$ to $-0.017 \pm 0.019$. Where every agent already holds every fact, RCI adds nothing, which is the further prediction of the sharing-only reading in Section~\ref{sec:framework}. This is the interventional counterpart of Section~\ref{sec:curve}: with the number of held facts assigned by the experimenter, training still leaves the accuracy at full information where it was.

\begin{table}[t]
\caption{The model of Equation~\ref{eq:model} on the 58 questions with four private facts (lineage 1, seeds 6 and 7). Each model has one parameter, fitted at $c = 1$ (italic); the other model cells are predictions. Reading equals holding: a missing fact is usable with probability $1 - (1 - q)^c$, with one probability $q$ per holder for arrival and use together. Transmission and integration: the arrival of facts is taken as measured, and an arrived fact is used with probability $\eta$. $f = (.235, .610, .823, .957)$.}
\label{tab:model}
\centering
\small
\begin{tabular}{@{}lcccc@{}}
\toprule
 & \multicolumn{4}{c}{Agents holding each private fact ($c$)} \\
 & 1 & 2 & 3 & 4 \\
\midrule
$G_1$, data & .828$_{\pm .031}$ & .912$_{\pm .026}$ & .916$_{\pm .025}$ & .925$_{\pm .024}$ \\
$G_1$, reading equals holding ($q = .73$) & \textit{.828} & .936 & .954 & .957 \\
$G_1$, transmission and integration ($\eta = .84$) & \textit{.828} & .901 & .932 & .957 \\
\midrule
$G_2$, data & .795$_{\pm .036}$ & .875$_{\pm .030}$ & .927$_{\pm .023}$ & .944$_{\pm .018}$ \\
$G_2$, reading equals holding ($q = .67$) & \textit{.795} & .927 & .952 & .957 \\
$G_2$, transmission and integration ($\eta = .75$) & \textit{.795} & .875 & .921 & .957 \\
\bottomrule
\end{tabular}
\end{table}

\paragraph{Transmission and integration.} The model of Section~\ref{sec:framework} separates the two steps between a fact held by one agent and a correct answer by another. The first step is measured. With one holder per fact, a fact that an agent lacks is written by another agent, word for word and in time, with probability 0.88 at \G{1} and 0.90 at \G{2} (0.95 and 0.97 with the tolerant criterion). If a fact read were as good as a fact held, the facts that arrive would put \G{1} at 0.897 and \G{2} at 0.907; the two generations are at 0.828 and 0.795. Fitting the one free parameter at $c = 1$ gives $\eta = 0.84$ (95\% interval 0.75 to 0.94) for \G{1} and $\eta = 0.75$ (0.65 to 0.87) for \G{2}: in the model, an arrived fact is used about four times in five. With $\eta$ fixed, and with the arrival of facts as measured at each level, the model predicts accuracy at two and three holders per fact, to which it was not fitted. It gives 0.901 and 0.932 against the observed 0.912 and 0.916 for \G{1}, and 0.875 and 0.921 against 0.875 and 0.927 for \G{2} (Table~\ref{tab:model}). All four errors are within 0.02.

A model without the integration step, in which one probability $q$ per holder stands for arrival and use together, fits $q = 0.73$ and $0.67$ at $c = 1$ and is too high at two and three holders by 0.02 to 0.05 (Figure~\ref{fig:questions}b). Proposition~\ref{prop:model}(iii) and~(iv) say what this model should show if the two-step model with independent arrival is right. Its fitted $q$ should equal the product of the arrival rate and the integration rate, and its predictions at intermediate $c$ should lie above those of the two-step model. The data agree on both counts. The fitted $q$, 0.73 and 0.67, is close to the product of the two rates, 0.74 and 0.68. Its predictions at two and three holders exceed those of the two-step model and all four observed accuracies. The model without integration overstates the gain from one holder to two and from one holder to three. Redundancy raises the chance that a fact arrives (to 0.96 and 0.97 with two and three holders) and does nothing for the reader. A model of RCI on these tasks thus has two parameters: an arrival rate that training raises from 0.02 to about 0.9, and an integration rate of about 0.8 that shows no trend over generations (Appendix~\ref{app:dial}).

The model also prices what perfect sharing could still add. With one holder per fact, \G{1} and \G{2} are 0.13 and 0.16 below $f(4)$, the accuracy of a group in which every agent is handed every fact (Table~\ref{tab:model}). The model splits this distance into two parts. With one holder per fact and every fact arriving, it puts accuracy at $\E f(1 + \mathrm{Bin}(3, \eta)) = 0.89$ for \G{1} and $0.84$ for \G{2}, the equivalent of 3.5 and 3.1 holders per fact for the untrained group, against 3.0 and 2.9 as measured. Facts that do not arrive thus account for 0.058 and 0.046 of the distance. The remaining 0.071 and 0.115 is integration, which no amount of sharing closes.

\subsection{Recursion needs the group's latest output}
\label{sec:stale}

A further generation could help simply because it is more training. The control separates this from recursion: same parent, same number of steps, same operator, but turns sampled from the untrained model. Table~\ref{tab:stale} reports the difference between each generation and its control.

\begin{table}[t]
\caption{Own output against stale output: the generation trained on its parent's turns minus the control trained from the same parent on the untrained model's turns, paired by question. Rows name the task set (HB: HiddenBench; SB: held-out SplitBench) and the generation that is compared with its control.}
\label{tab:stale}
\centering
\small
\begin{tabular}{@{}lcccc@{}}
\toprule
 & \multicolumn{2}{c}{Lineage 1} & \multicolumn{2}{c}{Lineage 2} \\
\cmidrule(lr){2-3} \cmidrule(l){4-5}
 & Accuracy & Shared & Accuracy & Shared \\
\midrule
HB, $G_2$ & $+.074_{\pm .024}$ & $+.119_{\pm .046}$ & $+.017_{\pm .026}$ & $+.154_{\pm .038}$ \\
HB, $G_3$ & $+.136_{\pm .022}$ & $+.212_{\pm .035}$ & $+.099_{\pm .019}$ & $+.223_{\pm .035}$ \\
\midrule
SB, $G_2$ & $+.137_{\pm .037}$ & $+.145_{\pm .034}$ & $-.030_{\pm .042}$ & $+.081_{\pm .029}$ \\
SB, $G_3$ & $+.169_{\pm .044}$ & $+.137_{\pm .034}$ & $+.085_{\pm .036}$ & $+.081_{\pm .032}$ \\
\bottomrule
\end{tabular}
\end{table}

\paragraph{Sharing regresses.} At the third generation the result is clear in both lineages and on both task sets. On HiddenBench \G{3} is above its control by $+0.136 \pm 0.022$ and $+0.099 \pm 0.019$ in accuracy and by $+0.21$ and $+0.22$ in sharing. The control does not merely fail to improve: it falls below its own parent \G{2}, by $0.072 \pm 0.019$ and $0.061 \pm 0.020$ in accuracy, and its sharing drops from 0.68 and 0.70 to 0.58 and 0.56, about where \G{1} was. Training a model that has learned to share on what the untrained model wrote pulls it back toward the untrained model.

\paragraph{Reasoning regresses too.} In the stale controls the curve itself moves (Table~\ref{tab:reweight}, Figure~\ref{fig:dose}c). Their distribution of available facts predicts an accuracy of 0.79. Three of the four controls are well below it, by $0.088$, $0.091$ and $0.055$, with intervals that exclude zero, and the fourth by $0.014$. Agents of the control of \G{3} that have every fact available are right 0.775 and 0.793 of the time, against 0.890 and 0.866 for \G{3} itself (paired: $+0.116 \pm 0.025$, $+0.058 \pm 0.025$). Of the gap between \G{3} and its control on these questions, the difference in available facts explains 0.03 of 0.14 in the first lineage and 0.04 of 0.09 in the second. In the terms of the model, the integration rate $\eta$ is 0.74 to 0.87 in the eight trained generations and 0.61, 0.61 and 0.70 in these three controls (Appendix~\ref{app:dial}). Stale training therefore costs more than the sharing it undoes: it also lowers what agents do with shared facts.

The controls differ from the generations in three observable ways. Their training rows are first turns of the untrained model that passed the check, and these are longer than the trained generations' turns (Table~\ref{tab:training}). Their training loss ends higher (Table~\ref{tab:training}, Appendix~\ref{app:repro}). And their agents write more in later rounds and agree on a wrong answer more often: in 10 to 13\% of runs in three of the four controls, against 4 to 6\% for the generations they are compared with.

\paragraph{The cost grows with depth.} At the second generation sharing is already better with own output ($+0.12 \pm 0.05$, $+0.15 \pm 0.04$), and the accuracy difference is $+0.074 \pm 0.024$ in the first lineage and $+0.017 \pm 0.026$ in the second. One generation later it is $+0.136$ and $+0.099$. The agent-level analysis locates the difference between the lineages at the second generation: the control of the first lineage is 0.088 below the accuracy that its available facts predict, and the control of the second 0.014.

\paragraph{Row count.} The control has fewer rows than the generation it is compared with, and matching the row count leaves the difference in place. A \G{2} trained on a random 669 of its rows is $+0.108 \pm 0.027$ above the control with 669 rows on HiddenBench, and it is not below the \G{2} trained on all rows (matched minus full: $+0.034 \pm 0.017$; Appendix~\ref{app:stalefull}).

\subsection{Held-out tasks from the training distribution}
\label{sec:splitbench}

On the 31 held-out SplitBench tasks (Appendix~\ref{app:full}) accuracy rises from 0.26 to 0.80 and 0.74 at \G{1} and to 0.86 and 0.82 at \G{4}. Here sharing is nearly complete after one generation (0.95 and 0.86 at \G{1}, 0.98 at \G{4}): the tasks are written in the style the model trained on, and it quotes their facts readily. The gradual rise of Figure~\ref{fig:main}a is thus a property of transfer to tasks written by others. Even with sharing at 0.97 or above, accuracy at \G{3} and \G{4} stays at 0.80 to 0.87, although these tasks were admitted because independent agents with every fact agree on them (0.92 of such agents give the agreed answer). Almost all errors that remain on this set are made with every fact stated (Appendix~\ref{app:sb}).

\section{Discussion}
\label{sec:discussion}

\paragraph{A two-factor account.} The results fit a simple account of RCI on hidden-profile tasks. Group accuracy is $\sum_m p_g(m)\,a_g(m)$. RCI acts on $p_g$: in each generation more agents have every fact in front of them, because more first turns state their author's facts, which is exactly what the protocol check rewards. The curve $a_g$ is how the model reasons with what it reads in a discussion, and training does not raise it: an agent with every fact available is as accurate after four generations as after one. Three measurements agree on this: the conditional accuracy $\alpha_g$ of runs with every fact stated, the agent-level accuracy $a_g(4)$, and the dial at $c = 4$, where the number of facts is assigned.

\paragraph{The bound in numbers.} On the questions with four private facts the levels of Equation~\ref{eq:chain} are, for the two lineages at \G{4}: $A_4 = 0.835, 0.852 \le a(4) = 0.86, 0.87 \le \pi = 0.92$. The group has closed 0.63 and 0.64 of the 0.65 and 0.66 that separate the untrained group (0.21) from the ceiling of sharing, and none of the 0.055 and 0.049 that separate this ceiling from the single informed agent.

\paragraph{Why the plateau comes early.} Equation~\ref{eq:gain} splits the gain of a generation into two parts. The first is the change in the share of agents that have at least $m$ facts, times the increment of the curve at $m$, summed over the thresholds. The second is the change in the prediction error. The first generation already brings $p_g(4)$ to about 0.7 and leaves most other agents one fact short, where accuracy is still about 0.72. From \G{1} to \G{4} the share of agents in the top cell rises by about 0.2. The curve is about 0.14 higher there, so this is worth $0.2 \times 0.14 \approx 0.03$. The lower thresholds add 0.01 to 0.02, for a predicted gain of 0.038 and 0.049. The observed gain on these questions is 0.029 and 0.027, and the difference is the change in the prediction error from \G{1} to \G{4} (Table~\ref{tab:reweight}). The plateau after \G{1} is thus what the curve predicts from the measured change in sharing.

\paragraph{What recursion is for.} If the first generation gets most of the accuracy, later generations still do three things. They raise sharing on tasks written by others, where it transfers gradually. They cut the tokens of a discussion by half or more. And they keep the model on its own distribution: the stale control shows that this is not a formality, since continuing on turns of the untrained model is worse than not continuing.

\paragraph{The two failures of human groups.} The account matches what is known about people. Human groups fail hidden profiles first because unique facts are not pooled, and second because members who do receive them weigh them by the option they already prefer \citep{stasser1985pooling, greitemeyer2003preference}. RCI largely removes the first failure. Most of the errors that remain are of the second kind. Of the wrong answers of trained agents, 62 to 78\% are the decoy that the shared facts favour, and at \G{4} two thirds of the wrong answers (68 and 65\%) come from agents that have every private fact available. Training on verified turns thus repairs the group-level cause of the hidden-profile failure and exposes the individual-level one.

\paragraph{A lesson for recursive self-improvement.} The loop of RCI improves what its check can see. The check verifies that facts are stated, and the stating of facts is what compounds over four generations. The use of facts, which the check does not see, does not compound: with every fact in front of it, a trained agent is no more accurate than the base model. The gain is therefore bounded by the selection signal and not by the number of rounds, and two independent lineages arrive at nearly the same ceiling (0.864 and 0.870).

\paragraph{How to raise the ceiling.} Whatever raises the group above this ceiling has to act on the curve $a$: a change in the distribution $p_g$ alone cannot. Three levers follow from the account. A base model that reasons better with full information raises $\pi$. A way of presenting shared facts that makes a fact read as usable as a fact held raises the integration rate $\eta$ toward one and closes the distance between a fact read and a fact given. This lever has support: \citet{babu2026consilience} report that controlling communication at inference time brings groups to the level of their full-information condition on most of the models they test. And a training signal that verifies the use of facts, and not only their statement, would let recursion act on reasoning as it now acts on sharing.

\section{Related Work}
\label{sec:related}

\paragraph{Hidden profiles.} The paradigm comes from social psychology \citep{stasser1985pooling}, where a meta-analysis finds that groups mention common information far more than unique information and solve hidden profiles much less often than groups with full information \citep{lu2012hidden}. Later work separates the pooling of information from its evaluation. Individuals who read a complete exchange of the facts still mostly miss the correct option, because they evaluate the facts in line with their initial preference \citep{greitemeyer2003preference}. Learning the other members' preferences at the start of a discussion also lowers the attention paid to the facts exchanged \citep{mojzisch2010knowing}. Our sharing and reasoning factors are the counterparts of these two stages. The turn check of RCI has a counterpart for each as well: it demands every private fact, and it demands a first turn without a stance, so that facts are exchanged before preferences are. \citet{li2026hiddenbench} bring the paradigm to language-model groups with HiddenBench and document the failure across fifteen models. \citet{babu2026consilience} address it by controlling communication at inference time, and compare the result with a full-information condition to separate access to evidence from the ability to integrate it. We study what training changes, and find that once training has repaired the pooling, an integration cost remains. The redundancy dial brings to language-model groups the manipulation of how many members hold an item. The arrival step of our model has the form of the information sampling model that Stasser and Titus proposed for human groups, in which an item known to several members enters the discussion when at least one of them mentions it \citep{reimer2010decision}.

\paragraph{Groups and their baselines.} Multi-agent debate improves on the answers of a single agent \citep{du2024debate}. \citet{he2026rci} argue that a plain vote over independent answers explains most of such gains, and they grade a group against equally costly independent agents. Our single informed agent serves a related purpose for a narrower question: it tells how much of a group's error is left once communication has succeeded.

\paragraph{Learning from a group's own output.} Besides \citet{he2026rci}, several recent works let a system of agents improve from the product of its own interaction. Some change the weights. \citet{zhuang2025ratchet} has a heterogeneous population of models verify one another's solutions and internalise the validated ones through parameter updates. \citet{feng2026singlemulti} alternate collaboration among models with distillation of the collaborative outputs into each of them. \citet{lee2026rsi} alternate the optimisation of multi-agent workflows with fine-tuning on the trajectories these generate, and \citet{luo2026agentark} distil multi-agent debate into a single agent. Others leave the weights fixed and improve the organisation of the team from its experience \citep{hao2026evolve, pappu2026selforganizing}. Single-model self-training on unlabeled data has a longer history \citep{huang2023selfimprove}. These works report that the next system is better. \citet{he2026rci} go one step further for RCI and show that the gain belongs to the group: a trained member is no more accurate alone, and in one lineage the share of first turns that cover every private fact triples. We measure both factors inside the discussion over four generations, link them to accuracy through an exact decomposition, and derive from it where the gain stops.

\paragraph{Recursive self-improvement and recursive training.} Recursive self-improvement has mostly been studied for single systems. \citet{zelikman2024stop} have a scaffolding program improve itself while the language model stays fixed, and \citet{zhang2026dgm} have a coding agent modify its own code and validate each change on benchmarks. Closer to RCI, \citet{subramaniam2025multiagent} fine-tune a society of models on data from their own multi-agent interaction, and report that it keeps improving over more rounds than single-agent self-improvement does. \citet{chen2026auditing} audit the evaluation evidence behind recursive self-improvement claims and find that reruns of the full loop are rare and that few studies compare an earlier and a later procedure from identical starting points at a matched budget. Our design supplies both kinds of evidence for RCI. The chain is run twice in independent lineages, and the stale-output control holds the parent and the number of training steps fixed and swaps the group that writes the training turns.

Training on generated data can also degrade a model over generations \citep{shumailov2024collapse}. In our chain a protocol check filters the data, and accuracy does not decline from the first generation to the fourth. The stale-output control shows a different sensitivity to the source of the data: output of an earlier, weaker model undoes part of what was learned and lowers accuracy at full information.

\section{Conclusion}
\label{sec:conclusion}

Recursive collective intelligence takes a group of 4B agents from 0.21 to 0.80 on hidden-profile tasks in one generation, without labels and with adapters on one consumer GPU. Further generations keep improving how reliably private facts are stated, reduce the tokens spent, and add little accuracy. Writing accuracy as a sum over the facts available to an agent shows why: RCI moves agents toward having every fact, and leaves untouched how well they answer once they have them. As long as that holds, this accuracy, 0.86 to 0.87 on HiddenBench, is the ceiling of the procedure. It lies below the 0.92 of one agent that is handed the facts, because a fact read in a discussion is worth less than a fact given: in our model it is used about four times in five. RCI buys what handing every fact to two more members would buy, and it must be fed with the group's current behaviour, since stale output costs both sharing and reasoning. For practitioners this suggests a division of labour: RCI for the communication failure, and a stronger base model, a better presentation of shared facts, or a training signal that verifies their use for what remains.

\section*{Ethical Considerations}

The work uses public benchmark tasks and tasks generated by a language model; no human subjects or personal data are involved. All experiments ran on one consumer GPU, about 2.5 hours per generation. Training agents to disclose every fact they hold is desirable on cooperative tasks such as these. In settings where an agent holds information that it should not disclose, the same behaviour would be a risk, and RCI-style training should not be applied there without a check that distinguishes the two.

\bibliographystyle{plainnat}
\bibliography{refs}

\clearpage
\appendix
\section{Notation and Proofs}
\label{app:proofs}

Table~\ref{tab:notation} lists the symbols of Section~\ref{sec:framework}. The proofs follow in the order of the statements.

\begin{table}[!htbp]
\caption{Symbols.}
\label{tab:notation}
\centering
\small
\begin{tabular}{@{}lp{0.7\linewidth}@{}}
\toprule
Symbol & Meaning \\
\midrule
$n$, $K$ & number of agents (4); number of private facts of a task \\
$O_j$, $O_j^{(c)}$ & private facts given to the agent in seat $j$; the same with $c$ holders per fact \\
$\theta_g$, \G{g} & model of generation $g$; \G{0} is untrained \\
$Y_j$ & 1 if the final answer of agent $j$ is correct \\
$A_g$, $A_g^{(c)}$ & per-agent accuracy of generation $g$; the same with $c$ holders per fact \\
$S$, $s_g$ & 1 if every private fact is written in the discussion; its probability \\
$\alpha_g$, $\beta_g$ & accuracy given $S = 1$ and given $S = 0$ \\
$M_j$ & number of private facts available to agent $j$ before its last turn \\
$p_g(m)$, $a_g(m)$ & distribution of $M$ (sharing); accuracy given $M = m$ (reasoning) \\
$T_g(m)$ & $P_g(M \ge m)$ \\
$\hat A_g$, $e_g$ & accuracy predicted from $p_g$ and a common curve $a$ (Equation~\ref{eq:pred}); the error $A_g - \hat A_g$ of the prediction \\
$\pi$ & accuracy of the single informed agent: one untrained agent that is given every fact and answers alone \\
$\delta$ & integration cost, $\pi - a(K)$ \\
$f(c)$ & accuracy of the untrained group with $c$ holders per fact, $A_0^{(c)}$ \\
$c^\ast_g$ & redundancy equivalent: $\tilde f(c^\ast_g) = A_g^{(1)}$, with $\tilde f$ the linear interpolation of $f$ \\
$\eta$ & integration rate: probability that an arrived fact becomes usable \\
$p^{(c)}$, $a^{(c)}(m; \eta)$, $A^{(c)}$ & in the two-step model with $c$ holders per fact: the measured distribution of $M$, the accuracy of an agent with $m$ facts available, and the accuracy of the group (Equation~\ref{eq:model}) \\
$t$, $r_c$ & probability that one holder writes a fact in time; arrival probability $1 - (1 - t)^c$ \\
$q$ & probability per holder in a model that takes reading for holding, its one parameter; equal to $t\eta$ when the two-step model has independent arrival and both models are fitted to the same accuracy at $c = 1$ (Proposition~\ref{prop:model}) \\
\bottomrule
\end{tabular}
\end{table}

\paragraph{Equations~\ref{eq:run} and~\ref{eq:agent}} are the law of total expectation over $S$ and over $M$, applied to the answer $Y$ of the agent in a uniformly drawn seat. A cell of probability zero has no conditional accuracy and contributes nothing, so the sums run over the cells that are reached.

\paragraph{Lemma~\ref{lem:split}.} Fix a cell $z$ and write $p, a$ for generation $g$ and $p', a'$ for generation $g'$. Expanding the right-hand side,
\[
(p' - p)\,\tfrac{a + a'}{2} + \tfrac{p + p'}{2}\,(a' - a) = p'a' - pa .
\]
Summing over $z$ gives Equation~\ref{eq:split}, since $A_g = \sum_z p_g(z)\,a_g(z)$. If $p_g(z) = 0$, the value $a_g(z)$ is not defined and does not enter $A_g$; setting it to $a_{g'}(z)$ makes $\Delta a(z) = 0$, so the cell contributes $\Delta p(z)\,a_{g'}(z)$ to the first sum and nothing to the second. A cell that neither generation reaches contributes nothing. For the second statement, any function $b$ on $\{0, \dots, K\}$ satisfies $b(M) = b(0) + \sum_{m=1}^{K} \mathbf{1}\{M \ge m\}\,[b(m) - b(m{-}1)]$, and therefore
\begin{equation}
\sum_{m=0}^{K} p_g(m)\,b(m) = b(0) + \sum_{m=1}^{K} T_g(m)\,[b(m) - b(m{-}1)] .
\label{eq:parts}
\end{equation}
Applying Equation~\ref{eq:parts} with $b = \bar a$ to both generations and subtracting gives $\sum_m \Delta p(m)\,\bar a(m) = \sum_{m=1}^{K} \Delta T(m)\,[\bar a(m) - \bar a(m{-}1)]$. The value of $\bar a$ at an $m$ that neither generation reaches does not change the sum. With $T_g(0) = 1$ and $T_g(K{+}1) = 0$, the coefficient of $\bar a(m)$ in the sum is $\Delta T(m) - \Delta T(m{+}1) = \Delta p(m)$, which is zero for such an $m$; the single terms at the thresholds $m$ and $m + 1$ can depend on the value chosen, and their sum does not. With $Z = S$, Equation~\ref{eq:split} reads $\Delta s\,\bar\alpha - \Delta s\,\bar\beta + \bar s\,\Delta\alpha + (1 - \bar s)\,\Delta\beta$, which is Equation~\ref{eq:shift}. \qed

\paragraph{Proposition~\ref{prop:ceiling}.} Where no trained generation reaches a value $m$, extend $a$ so that it stays non-decreasing; the statements hold for every such extension. Under Hypothesis~\ref{hyp:inv}, $a(K)$ is the accuracy at $M = K$ of any trained generation that reaches that cell. All eight trained models have agents in it on the questions with four private facts, so the estimate of $a(K)$ needs no extension. Under Hypothesis~\ref{hyp:inv}, $A_g = \sum_m p_g(m)\,a(m)$. (i) and (iii): since $\sum_m p_g(m) = 1$,
\[
a(K) - A_g = \sum_{m} p_g(m)\,[a(K) - a(m)] .
\]
Every summand is non-negative because $a$ is non-decreasing, so $A_g \le a(K)$, and the sum is zero exactly when $a(m) = a(K)$ wherever $p_g(m) > 0$. The summand for $m = K$ vanishes, and every other factor $a(K) - a(m)$ with $p_g(m) > 0$ is at most $a(K) - a(m_0)$, which gives the bound of (iii) because $\sum_{m<K} p_g(m) = 1 - p_g(K)$. (ii): apply Equation~\ref{eq:parts} with $b = a$ to $g$ and to $g'$ and subtract. Every increment $a(m) - a(m{-}1)$ is non-negative, and first-order dominance means $T_{g'}(m) \ge T_g(m)$ for all $m$. (iv): by Equation~\ref{eq:agent}, $A_g - \sum_m p_g(m)\,a(m) = \sum_m p_g(m)\,[a_g(m) - a(m)]$ for any curve $a$ and any model $g$; the identity uses neither the hypothesis nor the shape of $a$. If each difference with $p_g(m) > 0$ is at most $\varepsilon$, the right-hand side is at most $\varepsilon$, and $\sum_m p_g(m)\,a(m) \le a(K)$ because $a$ is non-decreasing. The right-hand side is a signed mean, in which differences of opposite sign offset each other. Equation~\ref{eq:gain}: for any function $a$ on $\{0, \dots, K\}$, Equation~\ref{eq:parts} with $b = a$, applied to $g$ and to $g'$, gives $\hat A_{g'} - \hat A_g = \sum_{m=1}^{K} [T_{g'}(m) - T_g(m)]\,[a(m) - a(m{-}1)]$, and $A_g = \hat A_g + e_g$ by the definition of $e_g$. For two trained generations of a lineage, with $a$ the common curve of Hypothesis~\ref{hyp:inv}, both errors are zero and the equation is part~(ii). \qed

\paragraph{Uniqueness of the redundancy equivalent.} If $f(1) < \dots < f(n)$, the interpolation $\tilde f$ is continuous and increasing on $[1, n]$ with image $[f(1), f(n)]$, so $\tilde f(c) = A_g^{(1)}$ has exactly one solution when $A_g^{(1)}$ lies in that interval and none otherwise.

\paragraph{Proposition~\ref{prop:model}.} The model makes three assumptions. The facts an agent holds are usable. Given the set of facts that arrived, each of them is usable with probability $\eta$, independently of the others. And an agent with $u$ usable facts is right with probability $f(u)$, whatever $c$ and $m$ are. Let $U_1, U_2, \dots$ be independent and uniform on $[0, 1]$, and let the $i$-th arrived fact be usable when $U_i \le \eta$. An agent that holds $c$ facts and has $m$ available then has $c + N$ usable facts, with $N = \sum_{i=1}^{m-c} \mathbf{1}\{U_i \le \eta\}$ binomial with parameters $m - c$ and $\eta$, so $a^{(c)}(m; \eta) = \E f(c + N)$ as in Equation~\ref{eq:model}, and averaging over the distribution of $M$ gives $A^{(c)}$. Neither step uses an assumption about how facts arrive. (i): $N$ is non-decreasing in $\eta$ and in $m$ for every realisation of the $U_i$, and $f$ is non-decreasing, so $\E f(c + N)$ is non-decreasing in both. At $\eta = 0$, $N = 0$ and the value is $f(c)$; at $\eta = 1$, $N = m - c$ and the value is $f(m)$. For $m > c$ and $\eta_1 < \eta_2$, the count at $\eta_2$ exceeds the count at $\eta_1$ when some $U_i$ with $i \le m - c$ falls in $(\eta_1, \eta_2]$, an event of positive probability. Since $f$ is strictly increasing, $a^{(c)}(m; \eta)$ is then strictly increasing in $\eta$, and as a polynomial in $\eta$ it is continuous. $A^{(c)}$ is the mixture of these functions with the weights $p^{(c)}(m)$, in which the term for $m = c$ is the constant $f(c)$. It is therefore continuous, equal to $f(c)$ at $\eta = 0$ and to $\sum_m p^{(c)}(m)\,f(m)$ at $\eta = 1$, and strictly increasing when some $m > c$ has positive weight, so it takes every value between the two ends exactly once. (ii): with $m = K$ we have $c + N \le K$ and so $\E f(c + N) \le f(K)$. Because $f$ is increasing, equality requires $N = K - c$ with probability one, which holds exactly when $\eta = 1$ or $K - c = 0$. (iii): under independent arrival a fact that the agent lacks is written in time by none of its $c$ holders with probability $(1 - t)^c$, so it arrives with probability $r_c$ and is usable with probability $\eta\,r_c$, independently across the $K - c$ facts. The number of usable facts beyond the $c$ held is therefore binomial with parameters $K - c$ and $\eta\,r_c$, and $A^{(c)} = \E f\big(c + \mathrm{Bin}(K{-}c, \eta\,r_c)\big)$ depends on $(t, \eta)$ through $\eta\,r_c$ only. For $c < K$ this expectation is strictly increasing in $\eta\,r_c$, by the coupling above and because $f$ is strictly increasing: a larger probability makes the count larger with positive probability. So $A^{(c)}$ determines $\eta\,r_c$ once $f$ is known. At $c = 1$, $r_1 = t$ is the arrival rate itself, and $\eta = q / t$ when $t > 0$; at $t = 0$ no fact arrives and $\eta$ does not enter. (iv): the function $h(x) = 1 - (1 - tx)^c$ is concave on $[0, 1]$ and, for $c \ge 2$ and $t > 0$, not linear; it has $h(0) = 0$ and $h(1) = r_c$. A concave function that is not linear lies strictly above its chord in the interior, so $h(\eta) > \eta\,h(1) = \eta\,r_c$ for $0 < \eta < 1$. Both models fit the same accuracy at $c = 1$, where each gives a missing fact one probability of being usable, $q$ in the first and $t\eta$ in the second; since accuracy is strictly increasing in that probability, $q = t\eta$. At $c$ holders the model that takes reading for holding, with transmissions independent across holders and facts, gives each missing fact the probability $1 - (1 - q)^c = h(\eta)$ of being usable, independently across facts, and the two-step model with independent arrival gives it $\eta\,r_c$. A larger success probability makes the binomial count larger in the coupling, and $f$ is strictly increasing, so the first model predicts the higher accuracy whenever $K - c \ge 1$. \qed

\paragraph{Equation~\ref{eq:cov}.} Suppose $p_g(K) > 0$. Let the task $\tau$ have distribution $\mu$, and let $\mathcal{T}_g$ be the set of tasks on which agents of generation $g$ reach the cell $M = K$, that is, those with $p_g(K \mid \tau) > 0$. Let $\E_\tau$ and $\mathrm{Cov}_\tau$ refer to $\mu$ conditioned on $\mathcal{T}_g$. Conditioning on $\tau$, $P_g(M{=}K) = \mu(\mathcal{T}_g)\,\E_\tau[p_g(K \mid \tau)]$ and $\E_g[Y\,\mathbf{1}\{M{=}K\}] = \mu(\mathcal{T}_g)\,\E_\tau[p_g(K \mid \tau)\,a_g(K, \tau)]$, so
\[
a_g(K) = \frac{\E_\tau[p_g(K \mid \tau)\,a_g(K, \tau)]}{\E_\tau[p_g(K \mid \tau)]}
\qquad\text{and}\qquad
a_g(K) - \E_\tau[a_g(K, \tau)] = \frac{\mathrm{Cov}_\tau\big(p_g(K \mid \tau),\, a_g(K, \tau)\big)}{\E_\tau[p_g(K \mid \tau)]} .
\]
The denominator equals $p_g(K) / \mu(\mathcal{T}_g)$, and it is $p_g(K)$ when the cell is reached on every task. The covariance vanishes as $p_g(K \mid \tau) \to 1$ for every $\tau$, because its absolute value is at most $1 - \E_\tau[p_g(K \mid \tau)]$. Table~\ref{tab:qlevel} compares the pooled value with the average over questions.

The argument of Proposition~\ref{prop:ceiling}(i) also holds task by task. Suppose that every task $\tau$ has a non-decreasing curve $a(\cdot, \tau)$ on $\{0, \dots, K\}$ that equals $a_g(m, \tau)$ for every trained generation $g$ and every $m$ that it reaches on $\tau$. Then $A_g = \E_\mu \sum_m p_g(m \mid \tau)\,a(m, \tau) \le \E_\mu[a(K, \tau)]$, with the averages over all tasks. Invariance task by task does not make the pooled $a_g(K)$ equal across generations, since the weights $p_g(K \mid \tau)$ change with $g$. For each generation, Equation~\ref{eq:cov} gives the pooled value minus the mean over the tasks that reach the cell.

\section{Limitations and Future Work}
\label{app:limits}

This appendix collects the limits of the evidence and the experiments that would extend it.

\paragraph{Scope of the evidence.} We study one model family at one size, one protocol, and groups of four. Larger models reason better with full information, and whether they leave the same integration cost is the natural next experiment. All evaluation tasks are hidden-profile decisions among three options. HiddenBench has 65 of them and our held-out set 31. A paired contrast between trained generations is detected with 80\% power from about 0.04 to 0.06 on HiddenBench, and only from larger values on the held-out set, and every statement that a quantity does not move holds at the resolution of its contrast. The account is specific to tasks in which every private fact matters and can be quoted; tasks in which facts must be selected or summarised before they are shared would test whether sharing and reasoning separate as cleanly there. Finally, a group of four with one holder per fact does not exceed one agent that is given every fact, at several times the tokens. Our analysis explains the group's behaviour and does not argue that distributing information is preferable when it can be avoided.

\paragraph{The replication setting.} Our training tasks were written by a 4B model and are fewer (197) than those of \citet{he2026rci} (501), and our adapters replace their full-parameter training. The chain is a replication in a cheaper setting, and generations 3 and 4 follow a recipe that we extended from the first two. Each lineage is a single training run per generation, and hyperparameters were not tuned. Repeating the analysis on a chain trained with the original writer and full-parameter updates would show how much of the picture depends on these choices.

\paragraph{Measurement.} The sharing measures are word-for-word matches, which undercount paraphrase. A tolerant criterion gives the same picture (Appendix~\ref{app:soft}), and neither measures whether a stated fact was read and understood. Conditioning on stated or available facts is observational. We control for the difficulty of questions by pairing and by the single informed agent on the same questions, and the redundancy dial gives an interventional check, on one lineage, two seeds and two trained generations. Running the dial on every generation of both lineages would extend that check to the whole chain.

\paragraph{Departures from one curve.} The curve of Hypothesis~\ref{hyp:inv} shows no net change from \G{1} to \G{4}, and it is not exactly constant in between. \G{2} is below its prediction in both lineages ($-0.023$ and $-0.027$, with intervals that exclude zero), which matches its dip in Figure~\ref{fig:main}b, and \G{1} of the second lineage is above it ($+0.028$). In the agent-level split, the reasoning term is negative from \G{1} to \G{2} in the second lineage and positive from \G{2} to \G{3} in the first, with intervals that exclude zero (Table~\ref{tab:agentshift}). The errors of the four generations in Table~\ref{tab:reweight} average to zero within a lineage by construction, because the curve is pooled over the generations that it predicts. When the predicted generation is left out of the curve, the errors reach $0.04$ (Table~\ref{tab:qlevel}). These departures are small against the range of the curve and do not grow with the generation; a longer chain would show whether they are noise around one curve or the start of a slow drift. Hypothesis~\ref{hyp:inv} would be refuted by a generation whose agents with every fact available are clearly more accurate than those of \G{1}, and the design would detect a difference of 0.06 to 0.07.

\paragraph{Tasks from the training distribution.} The invariance of accuracy at full information is measured on HiddenBench, whose tasks were written by others. On the 31 held-out SplitBench tasks sharing is nearly saturated from \G{1}, and accuracy still rises from \G{1} to \G{4}, by $+0.054 \pm 0.042$ and $+0.077 \pm 0.037$. So does the accuracy of agents that have every fact available: it is 0.80, 0.82, 0.87 and 0.86 in the first lineage and 0.74, 0.79, 0.81 and 0.82 in the second ($+0.050 \pm 0.043$ and $+0.072 \pm 0.038$ from \G{1} to \G{4}; $+0.062 \pm 0.034$ with the lineages pooled). With 31 questions, only the overall gain of the second lineage exceeds twice its standard error, but both lineages point the same way, and the same contrast on HiddenBench is $+0.005 \pm 0.013$. The agents' second turns suggest where a gain could come from, since their accuracy on this set rises from 0.47 and 0.37 at \G{1} to 0.63 and 0.70 at \G{4} (Appendix~\ref{app:sb}). A larger held-out set from the training distribution would settle whether later generations also answer better from shared facts on tasks of the kind they were trained on.

\paragraph{The order of the analyses.} The agent-level analysis was designed after we had seen the run-level results, on the same evaluation runs. The two-step model of Equation~\ref{eq:model} was specified after the one-parameter model had been compared with the dial: its predictions at two and three holders are out of sample for the parameter $\eta$ and not for the specification. Both should be read as accounts that fit these data, and a confirmation on new runs would strengthen them.

\paragraph{The model.} The model takes the curve $f$ of the untrained group as the accuracy of a trained agent with the same number of usable facts. The dial supports this at four facts, where trained and untrained groups agree, and cannot test it below. The curve $f$ is measured in groups, whose agents also read a few facts, so $\eta$ is a rate relative to the untrained group. At one holder per fact $f(1)$ is the untrained group's own accuracy, so the fit returns $\eta = 0$ for that group by construction, and the model says nothing about how the untrained model integrates. The integration rate $\eta$ is an effective parameter: the records do not show whether a given fact was understood. Its value depends on the criterion for arrival. With the tolerant criterion arrival is higher (0.95 and 0.97) and $\eta$ lower (0.77 and 0.69), and their product is 0.73 and 0.67, against 0.74 and 0.68 with the word-for-word criterion. Of the four errors of the one-parameter model at two and three holders, one has a bootstrap interval that excludes zero, so the comparison of the two models rests on the size and the common sign of the errors. Independence of arrival across holders is also an approximation: it predicts an arrival rate of 0.99 to 1.00 at two and three holders, where we measure 0.96 and 0.97.

\paragraph{The stale-output control.} Why stale training lowers accuracy at full information is not explained. The controls' training rows are longer, their loss ends higher, and their agents agree on wrong answers more often. Which of these, if any, lowers the use of shared facts needs an ablation, for instance a control trained on stale turns cut to the length of the generations' turns. At the second generation the accuracy advantage of own output holds in the first lineage only ($+0.074 \pm 0.024$ against $+0.017 \pm 0.026$), and the integration rate of the second lineage's control is not below that of its generation. The accuracy benefit of recursion therefore rests on the contrast at the third generation, and controls at further depths would trace how it grows.

\FloatBarrier
\section{Full Results}
\label{app:full}

Tables~\ref{tab:fullhb} and~\ref{tab:fullsb} give every model on both task sets with standard errors over questions, including the stale controls and the \G{2} trained on a matched number of rows. Table~\ref{tab:splitbench} repeats Table~\ref{tab:chain} on the held-out SplitBench tasks.

\begin{table}[!htbp]
\caption{HiddenBench, every model, mean and standard error over the 65 questions. Shared: every private fact stated word for word; (tol.): with the tolerant criterion of Appendix~\ref{app:soft}. Plurality: the most frequent answer of the group is correct. Same wrong: all four agents give the same wrong answer.}
\label{tab:fullhb}
\centering
\small
\setlength{\tabcolsep}{4pt}
\begin{tabular}{@{}l c cccccc c@{}}
\toprule
 & Runs & Accuracy & Plurality & Any & Shared & Shared (tol.) & Same wrong & Tok.\,(k) \\
\midrule
Untrained ($G_0$) & 260 & .210$_{\pm .022}$ & .146$_{\pm .024}$ & .473$_{\pm .044}$ & .000$_{\pm .000}$ & .023$_{\pm .017}$ & .208$_{\pm .034}$ & 31.9 \\
\midrule
$G_1$, lineage 1 & 260 & .784$_{\pm .031}$ & .785$_{\pm .037}$ & .915$_{\pm .023}$ & .619$_{\pm .036}$ & .781$_{\pm .030}$ & .046$_{\pm .016}$ & 50.5 \\
$G_2$, lineage 1 & 260 & .764$_{\pm .033}$ & .777$_{\pm .037}$ & .912$_{\pm .029}$ & .677$_{\pm .035}$ & .850$_{\pm .022}$ & .062$_{\pm .022}$ & 26.4 \\
$G_3$, lineage 1 & 260 & .828$_{\pm .032}$ & .815$_{\pm .040}$ & .938$_{\pm .023}$ & .788$_{\pm .034}$ & .915$_{\pm .018}$ & .038$_{\pm .016}$ & 25.4 \\
$G_4$, lineage 1 & 260 & .818$_{\pm .036}$ & .823$_{\pm .040}$ & .912$_{\pm .029}$ & .873$_{\pm .031}$ & .950$_{\pm .016}$ & .062$_{\pm .021}$ & 24.2 \\
\midrule
$G_1$, lineage 2 & 260 & .808$_{\pm .032}$ & .823$_{\pm .036}$ & .900$_{\pm .026}$ & .592$_{\pm .039}$ & .758$_{\pm .031}$ & .081$_{\pm .023}$ & 66.3 \\
$G_2$, lineage 2 & 260 & .786$_{\pm .036}$ & .788$_{\pm .041}$ & .900$_{\pm .032}$ & .704$_{\pm .035}$ & .873$_{\pm .023}$ & .062$_{\pm .025}$ & 27.1 \\
$G_3$, lineage 2 & 260 & .824$_{\pm .033}$ & .835$_{\pm .037}$ & .938$_{\pm .023}$ & .785$_{\pm .033}$ & .919$_{\pm .019}$ & .042$_{\pm .019}$ & 26.1 \\
$G_4$, lineage 2 & 260 & .838$_{\pm .033}$ & .862$_{\pm .037}$ & .942$_{\pm .021}$ & .850$_{\pm .032}$ & .965$_{\pm .012}$ & .035$_{\pm .015}$ & 24.2 \\
\midrule
Stale control of $G_2$, lineage 1 & 260 & .690$_{\pm .038}$ & .669$_{\pm .044}$ & .835$_{\pm .035}$ & .558$_{\pm .034}$ & .731$_{\pm .030}$ & .131$_{\pm .030}$ & 36.3 \\
Stale control of $G_3$, lineage 1 & 260 & .692$_{\pm .036}$ & .669$_{\pm .043}$ & .865$_{\pm .031}$ & .577$_{\pm .039}$ & .754$_{\pm .030}$ & .104$_{\pm .027}$ & 31.2 \\
Stale control of $G_2$, lineage 2 & 260 & .768$_{\pm .036}$ & .777$_{\pm .038}$ & .835$_{\pm .035}$ & .550$_{\pm .040}$ & .815$_{\pm .028}$ & .135$_{\pm .028}$ & 69.4 \\
Stale control of $G_3$, lineage 2 & 260 & .725$_{\pm .032}$ & .735$_{\pm .035}$ & .885$_{\pm .029}$ & .562$_{\pm .037}$ & .781$_{\pm .032}$ & .065$_{\pm .024}$ & 29.1 \\
\midrule
$G_2$ on 669 rows, lineage 1 & 260 & .798$_{\pm .033}$ & .800$_{\pm .039}$ & .919$_{\pm .026}$ & .746$_{\pm .034}$ & .838$_{\pm .024}$ & .035$_{\pm .015}$ & 28.1 \\
\bottomrule
\end{tabular}
\end{table}

\begin{table}[!htbp]
\caption{Held-out SplitBench, every model, mean and standard error over the 31 questions. Columns as in Table~\ref{tab:fullhb}.}
\label{tab:fullsb}
\centering
\small
\setlength{\tabcolsep}{4pt}
\begin{tabular}{@{}l c cccccc c@{}}
\toprule
 & Runs & Accuracy & Plurality & Any & Shared & Shared (tol.) & Same wrong & Tok.\,(k) \\
\midrule
Untrained ($G_0$) & 124 & .258$_{\pm .046}$ & .177$_{\pm .048}$ & .508$_{\pm .072}$ & .000$_{\pm .000}$ & .008$_{\pm .008}$ & .387$_{\pm .066}$ & 25.7 \\
\midrule
$G_1$, lineage 1 & 124 & .802$_{\pm .040}$ & .766$_{\pm .056}$ & .952$_{\pm .018}$ & .952$_{\pm .018}$ & .968$_{\pm .015}$ & .040$_{\pm .017}$ & 34.5 \\
$G_2$, lineage 1 & 124 & .817$_{\pm .040}$ & .815$_{\pm .050}$ & .952$_{\pm .018}$ & .952$_{\pm .018}$ & .960$_{\pm .017}$ & .032$_{\pm .015}$ & 20.2 \\
$G_3$, lineage 1 & 124 & .869$_{\pm .032}$ & .895$_{\pm .041}$ & .984$_{\pm .011}$ & .992$_{\pm .008}$ & 1.000$_{\pm .000}$ & .016$_{\pm .011}$ & 19.2 \\
$G_4$, lineage 1 & 124 & .857$_{\pm .039}$ & .879$_{\pm .043}$ & .960$_{\pm .023}$ & .984$_{\pm .011}$ & .984$_{\pm .011}$ & .040$_{\pm .023}$ & 18.7 \\
\midrule
$G_1$, lineage 2 & 124 & .742$_{\pm .055}$ & .710$_{\pm .061}$ & .831$_{\pm .048}$ & .863$_{\pm .032}$ & .895$_{\pm .030}$ & .153$_{\pm .049}$ & 69.8 \\
$G_2$, lineage 2 & 124 & .790$_{\pm .048}$ & .782$_{\pm .058}$ & .927$_{\pm .031}$ & .960$_{\pm .017}$ & .976$_{\pm .013}$ & .065$_{\pm .026}$ & 20.5 \\
$G_3$, lineage 2 & 124 & .804$_{\pm .049}$ & .782$_{\pm .065}$ & .935$_{\pm .028}$ & .968$_{\pm .015}$ & .984$_{\pm .011}$ & .056$_{\pm .028}$ & 19.3 \\
$G_4$, lineage 2 & 124 & .819$_{\pm .048}$ & .831$_{\pm .058}$ & .919$_{\pm .039}$ & .984$_{\pm .011}$ & .992$_{\pm .008}$ & .081$_{\pm .039}$ & 18.5 \\
\midrule
Stale control of $G_2$, lineage 1 & 124 & .679$_{\pm .052}$ & .637$_{\pm .060}$ & .847$_{\pm .053}$ & .806$_{\pm .032}$ & .839$_{\pm .030}$ & .145$_{\pm .053}$ & 40.3 \\
Stale control of $G_3$, lineage 1 & 124 & .700$_{\pm .057}$ & .637$_{\pm .072}$ & .863$_{\pm .045}$ & .855$_{\pm .034}$ & .927$_{\pm .031}$ & .121$_{\pm .045}$ & 23.4 \\
Stale control of $G_2$, lineage 2 & 124 & .821$_{\pm .053}$ & .823$_{\pm .057}$ & .887$_{\pm .048}$ & .879$_{\pm .026}$ & .935$_{\pm .020}$ & .089$_{\pm .039}$ & 64.9 \\
Stale control of $G_3$, lineage 2 & 124 & .720$_{\pm .050}$ & .710$_{\pm .059}$ & .887$_{\pm .038}$ & .887$_{\pm .023}$ & .944$_{\pm .019}$ & .097$_{\pm .036}$ & 22.9 \\
\midrule
$G_2$ on 669 rows, lineage 1 & 124 & .865$_{\pm .037}$ & .855$_{\pm .043}$ & .960$_{\pm .026}$ & .952$_{\pm .018}$ & .968$_{\pm .015}$ & .024$_{\pm .024}$ & 20.5 \\
\bottomrule
\end{tabular}
\end{table}

\begin{table}[!htbp]
\caption{Held-out SplitBench (31 tasks, seeds 6 to 9). Columns as in Table~\ref{tab:chain}; standard errors are at most 0.07.}
\label{tab:splitbench}
\centering
\small
\begin{tabular}{@{}lccccc@{}}
\toprule
 & Accuracy & Plurality & Any & Shared & Tokens (k) \\
\midrule
Untrained ($G_0$) & .258 & .177 & .508 & .000 & 25.7 \\
$G_1$ & .802 / .742 & .766 / .710 & .952 / .831 & .952 / .863 & 34.5 / 69.8 \\
$G_2$ & .817 / .790 & .815 / .782 & .952 / .927 & .952 / .960 & 20.2 / 20.5 \\
$G_3$ & .869 / .804 & .895 / .782 & .984 / .935 & .992 / .968 & 19.2 / 19.3 \\
$G_4$ & .857 / .819 & .879 / .831 & .960 / .919 & .984 / .984 & 18.7 / 18.5 \\
\bottomrule
\end{tabular}
\end{table}

\FloatBarrier
\section{Evaluation Seeds}
\label{app:seeds}

Table~\ref{tab:seeds} gives accuracy and sharing for each of the four evaluation seeds. The ordering of the generations in sharing holds in most single seeds. The ordering in accuracy between \G{1} and \G{2} and between \G{3} and \G{4} does not, and we do not interpret those two differences.

\begin{table}[!htbp]
\caption{HiddenBench by evaluation seed (65 runs per cell).}
\label{tab:seeds}
\centering
\footnotesize
\begin{tabular}{@{}l cccc c cccc@{}}
\toprule
 & \multicolumn{4}{c}{Accuracy, by seed} & SD over & \multicolumn{4}{c}{Shared, by seed} \\
\cmidrule(lr){2-5} \cmidrule(l){7-10}
 & 6 & 7 & 8 & 9 & seeds & 6 & 7 & 8 & 9 \\
\midrule
Untrained ($G_0$) & .188 & .269 & .204 & .177 & .041 & .00 & .00 & .00 & .00 \\
\midrule
$G_1$, lineage 1 & .754 & .854 & .765 & .762 & .047 & .60 & .66 & .57 & .65 \\
$G_2$, lineage 1 & .754 & .804 & .735 & .765 & .029 & .68 & .66 & .72 & .65 \\
$G_3$, lineage 1 & .831 & .827 & .850 & .804 & .019 & .72 & .80 & .82 & .82 \\
$G_4$, lineage 1 & .808 & .835 & .800 & .831 & .017 & .91 & .85 & .88 & .86 \\
\midrule
$G_1$, lineage 2 & .792 & .823 & .762 & .854 & .040 & .58 & .57 & .51 & .71 \\
$G_2$, lineage 2 & .754 & .796 & .792 & .800 & .021 & .66 & .65 & .72 & .78 \\
$G_3$, lineage 2 & .812 & .815 & .838 & .831 & .013 & .77 & .85 & .72 & .80 \\
$G_4$, lineage 2 & .819 & .846 & .835 & .854 & .015 & .85 & .86 & .89 & .80 \\
\midrule
Stale control of $G_2$, lineage 1 & .673 & .696 & .704 & .688 & .013 & .48 & .66 & .55 & .54 \\
Stale control of $G_3$, lineage 1 & .662 & .731 & .704 & .673 & .031 & .57 & .57 & .65 & .52 \\
Stale control of $G_2$, lineage 2 & .788 & .765 & .773 & .746 & .018 & .52 & .58 & .51 & .58 \\
Stale control of $G_3$, lineage 2 & .669 & .731 & .750 & .750 & .038 & .55 & .49 & .63 & .57 \\
\midrule
$G_2$ on 669 rows, lineage 1 & .846 & .773 & .792 & .781 & .033 & .74 & .80 & .77 & .68 \\
\bottomrule
\end{tabular}
\end{table}

\FloatBarrier
\section{Rounds and First Turns}
\label{app:rounds}

Table~\ref{tab:rounds} follows a discussion through its three rounds: what the first turn does, how many private facts are on the table after each round, how accurate the answers of each turn are, and how much is written.

\begin{table}[!htbp]
\caption{HiddenBench by round. Own facts: share of first turns that state every private fact of their author word for word (agents with a private fact only). Answer: share of first turns that submit an answer. Facts stated: share of private facts written by some agent up to that round. Accuracy at turn: share of agents whose answer at that turn is correct; an agent without an answer counts as wrong. Tokens: completion tokens per agent.}
\label{tab:rounds}
\centering
\small
\setlength{\tabcolsep}{4.5pt}
\begin{tabular}{@{}l cc ccc ccc ccc@{}}
\toprule
 & \multicolumn{2}{c}{First turn} & \multicolumn{3}{c}{Facts stated after round} & \multicolumn{3}{c}{Accuracy at turn} & \multicolumn{3}{c}{Tokens written at turn} \\
\cmidrule(lr){2-3} \cmidrule(lr){4-6} \cmidrule(lr){7-9} \cmidrule(l){10-12}
 & own facts & answer & 1 & 2 & 3 & 1 & 2 & 3 & 1 & 2 & 3 \\
\midrule
Untrained ($G_0$) & .00 & .99 & .00 & .02 & .04 & .16 & .16 & .20 & 1257 & 1193 & 1046 \\
\midrule
$G_1$, lineage 1 & .85 & .06 & .85 & .85 & .86 & .01 & .53 & .70 & 999 & 1002 & 788 \\
$G_2$, lineage 1 & .88 & .02 & .88 & .88 & .88 & .00 & .66 & .76 & 680 & 785 & 706 \\
$G_3$, lineage 1 & .91 & .01 & .91 & .91 & .91 & .00 & .72 & .82 & 558 & 761 & 665 \\
$G_4$, lineage 1 & .94 & .00 & .94 & .94 & .94 & .00 & .69 & .81 & 390 & 706 & 617 \\
\midrule
$G_1$, lineage 2 & .83 & .06 & .82 & .83 & .83 & .01 & .51 & .70 & 1468 & 1092 & 809 \\
$G_2$, lineage 2 & .89 & .02 & .88 & .88 & .88 & .00 & .70 & .78 & 751 & 854 & 703 \\
$G_3$, lineage 2 & .92 & .01 & .91 & .91 & .91 & .00 & .75 & .82 & 584 & 862 & 746 \\
$G_4$, lineage 2 & .94 & .00 & .93 & .93 & .93 & .00 & .76 & .83 & 423 & 730 & 642 \\
\midrule
Stale control of $G_2$, lineage 1 & .83 & .04 & .83 & .84 & .84 & .00 & .51 & .66 & 989 & 1182 & 849 \\
Stale control of $G_3$, lineage 1 & .84 & .05 & .83 & .84 & .84 & .00 & .55 & .68 & 998 & 1233 & 909 \\
Stale control of $G_2$, lineage 2 & .82 & .05 & .82 & .83 & .83 & .01 & .45 & .65 & 1051 & 1077 & 743 \\
Stale control of $G_3$, lineage 2 & .83 & .07 & .83 & .83 & .83 & .01 & .62 & .72 & 978 & 959 & 769 \\
\bottomrule
\end{tabular}
\end{table}

\FloatBarrier
\section{Outcomes and Turn-Level Accuracy}
\label{app:outcomes}

Table~\ref{tab:outcomes} gives three records for the untrained model, the eight generations and the four stale controls. The first is the distribution of the number of correct agents per run. The second is the share of runs in which all four agents give the same wrong answer. The third is the per-agent accuracy of the answers submitted at the second and at the third turn, where an agent without an answer at that turn counts as wrong.

\begin{table}[!htbp]
\caption{Outcomes on HiddenBench (260 runs per model).}
\label{tab:outcomes}
\centering
\small
\begin{tabular}{@{}l ccccc c cc@{}}
\toprule
 & \multicolumn{5}{c}{Correct agents in a run} & Same wrong & \multicolumn{2}{c}{Accuracy at turn} \\
\cmidrule(lr){2-6} \cmidrule(l){8-9}
 & 4 & 3 & 2 & 1 & 0 & answer & 2 & 3 \\
\midrule
Untrained ($G_0$) & .050 & .077 & .062 & .285 & .527 & .208 & .160 & .205 \\
$G_1$, lineage 1 & .612 & .146 & .092 & .065 & .085 & .046 & .533 & .699 \\
$G_2$, lineage 1 & .565 & .181 & .088 & .077 & .088 & .062 & .661 & .756 \\
$G_3$, lineage 1 & .688 & .123 & .062 & .065 & .062 & .038 & .721 & .821 \\
$G_4$, lineage 1 & .688 & .123 & .050 & .050 & .088 & .062 & .693 & .811 \\
$G_1$, lineage 2 & .688 & .119 & .027 & .065 & .100 & .081 & .509 & .699 \\
$G_2$, lineage 2 & .604 & .177 & .077 & .042 & .100 & .062 & .698 & .784 \\
$G_3$, lineage 2 & .673 & .142 & .054 & .069 & .062 & .042 & .754 & .822 \\
$G_4$, lineage 2 & .688 & .154 & .038 & .062 & .058 & .035 & .762 & .835 \\
Stale control of $G_2$, lineage 1 & .515 & .150 & .081 & .088 & .165 & .131 & .514 & .661 \\
Stale control of $G_3$, lineage 1 & .515 & .123 & .112 & .115 & .135 & .104 & .550 & .685 \\
Stale control of $G_2$, lineage 2 & .662 & .108 & .038 & .027 & .165 & .135 & .445 & .650 \\
Stale control of $G_3$, lineage 2 & .515 & .181 & .108 & .081 & .115 & .065 & .618 & .723 \\
\bottomrule
\end{tabular}
\end{table}

\FloatBarrier
\section{A Paraphrase-Tolerant Sharing Measure}
\label{app:soft}

The main text counts a fact as stated when it appears word for word. Table~\ref{tab:soft} adds a tolerant criterion: a fact is stated when a single agent turn contains at least 80\% of its distinct words of four or more letters. Untrained agents then state 28\% of the facts but all of them in only 2\% of runs. Trained generations rise from 0.76--0.78 to 0.95--0.97, and the stale-output controls again fall back to about the level of \G{1}. With this criterion the share of agents with every fact available rises from 0.84 and 0.81 at \G{1} to 0.96 and 0.98 at \G{4}. The accuracy of such agents is 0.81 to 0.87 over the eight generations, with no trend, as with the word-for-word criterion (Tables~\ref{tab:pm} and~\ref{tab:dosesoft}). The table also separates prompt and completion tokens.

\begin{table}[!htbp]
\caption{Share of private facts stated and share of runs with every fact stated, under the two criteria (HiddenBench).}
\label{tab:soft}
\centering
\small
\begin{tabular}{@{}l cc cc cc@{}}
\toprule
 & \multicolumn{2}{c}{Word for word} & \multicolumn{2}{c}{Tolerant} & \multicolumn{2}{c}{Tokens per run (k)} \\
\cmidrule(lr){2-3} \cmidrule(lr){4-5} \cmidrule(l){6-7}
 & Facts & All facts & Facts & All facts & Prompt & Completion \\
\midrule
Untrained ($G_0$) & .043 & .000 & .279 & .023 & 17.7 & 14.2 \\
$G_1$, lineage 1 & .856 & .619 & .933 & .781 & 37.6 & 12.9 \\
$G_2$, lineage 1 & .879 & .677 & .955 & .850 & 17.7 & 8.7 \\
$G_3$, lineage 1 & .909 & .788 & .975 & .915 & 17.4 & 8.0 \\
$G_4$, lineage 1 & .941 & .873 & .987 & .950 & 17.3 & 6.9 \\
$G_1$, lineage 2 & .830 & .592 & .927 & .758 & 50.5 & 15.9 \\
$G_2$, lineage 2 & .883 & .704 & .962 & .873 & 17.9 & 9.2 \\
$G_3$, lineage 2 & .913 & .785 & .979 & .919 & 17.4 & 8.8 \\
$G_4$, lineage 2 & .933 & .850 & .991 & .965 & 17.0 & 7.2 \\
Stale control of $G_2$, lineage 1 & .836 & .558 & .921 & .731 & 23.8 & 12.5 \\
Stale control of $G_3$, lineage 1 & .837 & .577 & .922 & .754 & 18.6 & 12.6 \\
Stale control of $G_2$, lineage 2 & .829 & .550 & .946 & .815 & 55.7 & 13.7 \\
Stale control of $G_3$, lineage 2 & .827 & .562 & .933 & .781 & 18.2 & 10.8 \\
\bottomrule
\end{tabular}
\end{table}

\FloatBarrier
\section{The Decomposition, Generation by Generation}
\label{app:decomp}

Table~\ref{tab:decomp} applies the run-level split of Equation~\ref{eq:shift} to the step from \G{1} to \G{4} and to every pair of consecutive trained generations. The sharing term is positive in all eight rows, and its interval excludes zero in seven. The other two terms change sign from row to row.

\begin{table}[!htbp]
\caption{Terms of the run-level split (Equation~\ref{eq:shift}) on HiddenBench, pooled over runs; the interval of the sharing term is a bootstrap over questions. The three terms add up to $\Delta A$.}
\label{tab:decomp}
\centering
\small
\begin{tabular}{@{}l c cc cc@{}}
\toprule
 & $\Delta A$ & Sharing & 95\% interval & Use of shared facts & Incomplete runs \\
\midrule
Lineage 1, $G_1 \to G_4$ & $+.035$ & $+.069$ & [$+.032$, $+.107$] & $+.006$ & $-.040$ \\
Lineage 1, $G_1 \to G_2$ & $-.019$ & $+.013$ & [$-.003$, $+.030$] & $-.008$ & $-.024$ \\
Lineage 1, $G_2 \to G_3$ & $+.063$ & $+.030$ & [$+.010$, $+.056$] & $+.034$ & $-.001$ \\
Lineage 1, $G_3 \to G_4$ & $-.010$ & $+.028$ & [$+.008$, $+.049$] & $-.022$ & $-.015$ \\
\midrule
Lineage 2, $G_1 \to G_4$ & $+.031$ & $+.068$ & [$+.032$, $+.103$] & $-.011$ & $-.025$ \\
Lineage 2, $G_1 \to G_2$ & $-.022$ & $+.025$ & [$+.008$, $+.047$] & $-.030$ & $-.017$ \\
Lineage 2, $G_2 \to G_3$ & $+.038$ & $+.017$ & [$+.002$, $+.036$] & $+.011$ & $+.010$ \\
Lineage 2, $G_3 \to G_4$ & $+.014$ & $+.016$ & [$+.001$, $+.033$] & $+.013$ & $-.015$ \\
\bottomrule
\end{tabular}
\end{table}

Table~\ref{tab:agentshift} gives the split of Lemma~\ref{lem:split} at the level of the agent, on the questions with four private facts. From \G{1} to \G{4} the sharing term is $+0.035$ and $+0.049$, and both intervals exclude zero. The reasoning term is $-0.006$ and $-0.022$, and both intervals include zero. As at the run level, the sharing term is positive in all eight rows and its interval excludes zero in seven, and the reasoning term changes sign from row to row.

\begin{table}[!htbp]
\caption{The agent-level split of Lemma~\ref{lem:split} with $Z = M$, on the 58 HiddenBench questions with four private facts, pooled over agents. Sharing: $\sum_m \Delta p(m)\,\bar a(m)$. Reasoning: $\sum_m \bar p(m)\,\Delta a(m)$. The two terms add up to $\Delta A$; intervals are 95\% bootstrap intervals over questions.}
\label{tab:agentshift}
\centering
\small
\begin{tabular}{@{}l c cc cc@{}}
\toprule
 & $\Delta A$ & Sharing & 95\% interval & Reasoning & 95\% interval \\
\midrule
Lineage 1, $G_1 \to G_4$ & $+.029$ & $+.035$ & [$+.010$, $+.063$] & $-.006$ & [$-.054$, $+.038$] \\
Lineage 1, $G_1 \to G_2$ & $-.020$ & $+.009$ & [$-.002$, $+.022$] & $-.030$ & [$-.070$, $+.007$] \\
Lineage 1, $G_2 \to G_3$ & $+.057$ & $+.017$ & [$+.003$, $+.031$] & $+.041$ & [$+.010$, $+.070$] \\
Lineage 1, $G_3 \to G_4$ & $-.008$ & $+.015$ & [$+.004$, $+.031$] & $-.023$ & [$-.065$, $+.018$] \\
\midrule
Lineage 2, $G_1 \to G_4$ & $+.027$ & $+.049$ & [$+.027$, $+.076$] & $-.022$ & [$-.070$, $+.022$] \\
Lineage 2, $G_1 \to G_2$ & $-.029$ & $+.026$ & [$+.011$, $+.042$] & $-.055$ & [$-.102$, $-.006$] \\
Lineage 2, $G_2 \to G_3$ & $+.036$ & $+.018$ & [$+.005$, $+.030$] & $+.018$ & [$-.013$, $+.050$] \\
Lineage 2, $G_3 \to G_4$ & $+.020$ & $+.008$ & [$+.001$, $+.017$] & $+.013$ & [$-.018$, $+.044$] \\
\bottomrule
\end{tabular}
\end{table}

\FloatBarrier
\section{Accuracy by Missing and by Available Facts}
\label{app:missing}

Table~\ref{tab:missing} splits the runs of the untrained model, the eight generations and the four stale controls by the number of private facts that no agent ever states. Table~\ref{tab:dose} gives the curves $a_g(m)$ for each lineage, pooled over agents, with the number of agents in every cell. Figure~\ref{fig:dose}a shows the corresponding curves with the two lineages pooled and with equal weight for every question that reaches a cell.

\begin{table}[!htbp]
\caption{Share of runs and per-agent accuracy by the number of private facts never stated in the run (HiddenBench, 260 runs per model).}
\label{tab:missing}
\centering
\small
\begin{tabular}{@{}l cc cc cc@{}}
\toprule
 & \multicolumn{2}{c}{None missing} & \multicolumn{2}{c}{One} & \multicolumn{2}{c}{Two or more} \\
\cmidrule(lr){2-3} \cmidrule(lr){4-5} \cmidrule(l){6-7}
 & runs & acc. & runs & acc. & runs & acc. \\
\midrule
Untrained ($G_0$) & .00 & -- & .00 & -- & 1.00 & .21 \\
$G_1$, lineage 1 & .62 & .86 & .28 & .75 & .10 & .44 \\
$G_2$, lineage 1 & .68 & .84 & .25 & .71 & .08 & .24 \\
$G_3$, lineage 1 & .79 & .89 & .15 & .75 & .06 & .22 \\
$G_4$, lineage 1 & .87 & .86 & .07 & .64 & .05 & .32 \\
$G_1$, lineage 2 & .59 & .90 & .26 & .78 & .15 & .50 \\
$G_2$, lineage 2 & .70 & .85 & .21 & .72 & .08 & .39 \\
$G_3$, lineage 2 & .78 & .87 & .17 & .78 & .05 & .29 \\
$G_4$, lineage 2 & .85 & .88 & .10 & .70 & .05 & .31 \\
Stale control of $G_2$, lineage 1 & .56 & .76 & .32 & .65 & .12 & .46 \\
Stale control of $G_3$, lineage 1 & .58 & .80 & .29 & .66 & .13 & .32 \\
Stale control of $G_2$, lineage 2 & .55 & .84 & .31 & .80 & .14 & .41 \\
Stale control of $G_3$, lineage 2 & .56 & .80 & .29 & .72 & .15 & .46 \\
\bottomrule
\end{tabular}
\end{table}

\begin{table}[!htbp]
\caption{Accuracy of an agent by the number of private facts available to it before its last turn, with the number of agents in parentheses (questions with four private facts; cells with fewer than 20 agents are omitted). First row: untrained agents that are given that many facts by the redundancy dial.}
\label{tab:dose}
\centering
\small
\begin{tabular}{@{}l cccc c@{}}
\toprule
 & \multicolumn{4}{c}{Accuracy by private facts available to the agent} & Agents with \\
 & 1 & 2 & 3 & 4 & all four \\
\midrule
Untrained, facts given (dial) & .23 {\scriptsize(464)} & .61 {\scriptsize(464)} & .82 {\scriptsize(464)} & .96 {\scriptsize(464)} & -- \\
\midrule
$G_1$, lineage 1 & .09 {\scriptsize(23)} & .63 {\scriptsize(35)} & .75 {\scriptsize(203)} & .86 {\scriptsize(667)} & .72 \\
$G_2$, lineage 1 & .32 {\scriptsize(25)} & -- & .68 {\scriptsize(181)} & .84 {\scriptsize(703)} & .76 \\
$G_3$, lineage 1 & .13 {\scriptsize(23)} & -- & .72 {\scriptsize(104)} & .89 {\scriptsize(784)} & .84 \\
$G_4$, lineage 1 & -- & .50 {\scriptsize(20)} & .68 {\scriptsize(56)} & .86 {\scriptsize(840)} & .91 \\
\midrule
$G_1$, lineage 2 & .52 {\scriptsize(33)} & .55 {\scriptsize(53)} & .76 {\scriptsize(218)} & .89 {\scriptsize(624)} & .67 \\
$G_2$, lineage 2 & -- & .52 {\scriptsize(27)} & .68 {\scriptsize(165)} & .85 {\scriptsize(717)} & .77 \\
$G_3$, lineage 2 & -- & -- & .75 {\scriptsize(115)} & .87 {\scriptsize(785)} & .85 \\
$G_4$, lineage 2 & -- & -- & .72 {\scriptsize(74)} & .88 {\scriptsize(828)} & .89 \\
\midrule
Stale control of $G_2$, lineage 1 & -- & .44 {\scriptsize(52)} & .66 {\scriptsize(259)} & .76 {\scriptsize(599)} & .65 \\
Stale control of $G_3$, lineage 1 & .18 {\scriptsize(22)} & .31 {\scriptsize(42)} & .62 {\scriptsize(241)} & .78 {\scriptsize(623)} & .67 \\
Stale control of $G_2$, lineage 2 & -- & .48 {\scriptsize(69)} & .76 {\scriptsize(251)} & .84 {\scriptsize(592)} & .64 \\
Stale control of $G_3$, lineage 2 & .28 {\scriptsize(29)} & .55 {\scriptsize(55)} & .70 {\scriptsize(244)} & .79 {\scriptsize(600)} & .65 \\
\bottomrule
\end{tabular}
\end{table}

Table~\ref{tab:pm} gives the whole distribution $p_g(m)$ behind Figure~\ref{fig:dose}b, with the word-for-word and with the tolerant criterion, and Table~\ref{tab:dosesoft} repeats the curve $a_g(m)$ with the tolerant criterion. With it, almost every agent of \G{4} has all four facts available (0.96 and 0.98), and accuracy in that cell is 0.81 to 0.87 over the eight generations with no trend. All four stale controls are below the generations they are compared with, three of them by more than 0.05 (0.74, 0.74, 0.81, 0.78).

\begin{table}[!htbp]
\caption{Distribution of the number of private facts available to an agent before its last turn (HiddenBench, questions with four private facts, 928 agents per model).}
\label{tab:pm}
\centering
\footnotesize
\begin{tabular}{@{}l cccc c cccc c@{}}
\toprule
 & \multicolumn{5}{c}{Word for word} & \multicolumn{5}{c}{Tolerant} \\
\cmidrule(lr){2-6} \cmidrule(l){7-11}
Facts available & 1 & 2 & 3 & 4 & mean & 1 & 2 & 3 & 4 & mean \\
\midrule
Untrained ($G_0$) & .939 & .061 & .000 & .000 & 1.06 & .547 & .349 & .083 & .020 & 1.58 \\
\midrule
$G_1$, lineage 1 & .025 & .038 & .219 & .719 & 3.63 & .001 & .016 & .142 & .841 & 3.82 \\
$G_2$, lineage 1 & .027 & .020 & .195 & .758 & 3.68 & .000 & .009 & .089 & .902 & 3.89 \\
$G_3$, lineage 1 & .025 & .018 & .112 & .845 & 3.78 & .000 & .006 & .061 & .932 & 3.93 \\
$G_4$, lineage 1 & .013 & .022 & .060 & .905 & 3.86 & .000 & .000 & .036 & .964 & 3.96 \\
\midrule
$G_1$, lineage 2 & .036 & .057 & .235 & .672 & 3.54 & .000 & .024 & .170 & .806 & 3.78 \\
$G_2$, lineage 2 & .020 & .029 & .178 & .773 & 3.70 & .001 & .010 & .088 & .901 & 3.89 \\
$G_3$, lineage 2 & .016 & .014 & .124 & .846 & 3.80 & .000 & .000 & .055 & .945 & 3.95 \\
$G_4$, lineage 2 & .019 & .009 & .080 & .892 & 3.84 & .000 & .000 & .023 & .977 & 3.98 \\
\midrule
Stale control of $G_2$, lineage 1 & .019 & .056 & .279 & .645 & 3.55 & .001 & .018 & .194 & .787 & 3.77 \\
Stale control of $G_3$, lineage 1 & .024 & .045 & .260 & .671 & 3.58 & .001 & .025 & .161 & .814 & 3.79 \\
Stale control of $G_2$, lineage 2 & .017 & .074 & .270 & .638 & 3.53 & .001 & .012 & .128 & .859 & 3.84 \\
Stale control of $G_3$, lineage 2 & .031 & .059 & .263 & .647 & 3.52 & .002 & .017 & .150 & .831 & 3.81 \\
\bottomrule
\end{tabular}
\end{table}

\begin{table}[!htbp]
\caption{Accuracy of an agent by available facts under the tolerant criterion, with the number of agents; cells below 20 agents are omitted.}
\label{tab:dosesoft}
\centering
\small
\setlength{\tabcolsep}{4pt}
\begin{tabular}{@{}l ccc@{}}
\toprule
 & \multicolumn{3}{c}{Facts available (tolerant)} \\
 & 2 & 3 & 4 \\
\midrule
$G_1$, lineage 1 & -- & .73 {\scriptsize(132)} & .83 {\scriptsize(780)} \\
$G_2$, lineage 1 & -- & .54 {\scriptsize(83)} & .81 {\scriptsize(837)} \\
$G_3$, lineage 1 & -- & .54 {\scriptsize(57)} & .87 {\scriptsize(865)} \\
$G_4$, lineage 1 & -- & .55 {\scriptsize(33)} & .85 {\scriptsize(895)} \\
\midrule
$G_1$, lineage 2 & .41 {\scriptsize(22)} & .66 {\scriptsize(158)} & .87 {\scriptsize(748)} \\
$G_2$, lineage 2 & -- & .62 {\scriptsize(82)} & .82 {\scriptsize(836)} \\
$G_3$, lineage 2 & -- & .59 {\scriptsize(51)} & .85 {\scriptsize(877)} \\
$G_4$, lineage 2 & -- & .57 {\scriptsize(21)} & .86 {\scriptsize(907)} \\
\midrule
Stale control of $G_2$, lineage 1 & -- & .57 {\scriptsize(180)} & .74 {\scriptsize(730)} \\
Stale control of $G_3$, lineage 1 & .35 {\scriptsize(23)} & .56 {\scriptsize(149)} & .74 {\scriptsize(755)} \\
Stale control of $G_2$, lineage 2 & -- & .64 {\scriptsize(119)} & .81 {\scriptsize(797)} \\
Stale control of $G_3$, lineage 2 & -- & .62 {\scriptsize(139)} & .78 {\scriptsize(771)} \\
\bottomrule
\end{tabular}
\end{table}

Table~\ref{tab:qlevel} addresses the mix of questions (Equation~\ref{eq:cov}) and the prediction of a generation that is left out of the curve. Its first columns compare the accuracy of agents with every fact available when it is pooled over agents and when it is averaged over questions. The two differ by at most 0.02 in every model, so the covariance term of Equation~\ref{eq:cov} is small. Its last columns give the error of Equation~\ref{eq:pred} when the curve is estimated on the other three generations of the lineage, so that the predicted generation contributes nothing to the curve that predicts it. These errors lie between $-0.037$ and $+0.043$. In a bootstrap resample in which the other three generations leave a cell of the predicted generation empty, that cell keeps its own accuracy and adds nothing to the error. This occurs for \G{1} only, in 8 and 12\% of the resamples.

\begin{table}[!htbp]
\caption{The mix of questions and the held-out prediction (58 questions with four private facts). Pooled: accuracy of agents with all four facts available, over agents. By question: the mean over questions of the same accuracy. Questions: questions on which some agent has all four facts available. Held-out error: observed accuracy minus Equation~\ref{eq:pred} with the curve $a$ estimated on the other three generations of the lineage, with its 95\% bootstrap interval over questions.}
\label{tab:qlevel}
\centering
\small
\begin{tabular}{@{}l c ccc c cc@{}}
\toprule
 & & \multicolumn{3}{c}{$a_g(4)$} & & \multicolumn{2}{c}{Held-out error} \\
\cmidrule(lr){3-5} \cmidrule(l){7-8}
 & $p_g(4)$ & pooled & by question & difference & Questions & obs.\ $-$ pred. & 95\% interval \\
\midrule
$G_1$, lineage 1 & .72 & .856 & .862 & $-.006$ & 56 & $+.013$ & [$-.018$, $+.046$] \\
$G_2$, lineage 1 & .76 & .845 & .848 & $-.003$ & 56 & $-.031$ & [$-.063$, $-.000$] \\
$G_3$, lineage 1 & .84 & .890 & .891 & $-.001$ & 56 & $+.026$ & [$-.001$, $+.052$] \\
$G_4$, lineage 1 & .91 & .861 & .863 & $-.002$ & 56 & $-.003$ & [$-.039$, $+.030$] \\
\cmidrule{1-8}
Stale control of $G_2$, lineage 1 & .65 & .756 & .751 & $+.005$ & 56 & -- & -- \\
Stale control of $G_3$, lineage 1 & .67 & .775 & .775 & $+.000$ & 56 & -- & -- \\
\midrule
$G_1$, lineage 2 & .67 & .889 & .880 & $+.009$ & 56 & $+.043$ & [$-.009$, $+.087$] \\
$G_2$, lineage 2 & .77 & .851 & .844 & $+.007$ & 56 & $-.037$ & [$-.071$, $-.004$] \\
$G_3$, lineage 2 & .85 & .866 & .868 & $-.002$ & 56 & $-.009$ & [$-.034$, $+.017$] \\
$G_4$, lineage 2 & .89 & .877 & .859 & $+.017$ & 57 & $+.009$ & [$-.021$, $+.037$] \\
\cmidrule{1-8}
Stale control of $G_2$, lineage 2 & .64 & .840 & .846 & $-.007$ & 56 & -- & -- \\
Stale control of $G_3$, lineage 2 & .65 & .793 & .811 & $-.017$ & 56 & -- & -- \\
\bottomrule
\end{tabular}
\end{table}

\FloatBarrier
\section{Confidence}
\label{app:confidence}

Agents submit a confidence with their answer. Table~\ref{tab:confidence} compares it for right and wrong answers.

\begin{table}[!htbp]
\caption{Stated confidence of final answers on HiddenBench (1{,}040 answers per model).}
\label{tab:confidence}
\centering
\small
\begin{tabular}{@{}l cc c cc@{}}
\toprule
 & \multicolumn{2}{c}{Mean confidence} & Share & \multicolumn{2}{c}{Accuracy when} \\
\cmidrule(lr){2-3} \cmidrule(l){5-6}
 & right & wrong & $\ge .8$ & $\ge .8$ & $< .8$ \\
\midrule
Untrained ($G_0$) & .74 & .78 & .87 & .18 & .41 \\
\midrule
$G_1$, lineage 1 & .78 & .73 & .86 & .83 & .51 \\
$G_2$, lineage 1 & .78 & .74 & .84 & .80 & .56 \\
$G_3$, lineage 1 & .78 & .73 & .87 & .87 & .57 \\
$G_4$, lineage 1 & .79 & .73 & .90 & .86 & .48 \\
\midrule
$G_1$, lineage 2 & .79 & .74 & .90 & .84 & .46 \\
$G_2$, lineage 2 & .78 & .72 & .83 & .84 & .52 \\
$G_3$, lineage 2 & .77 & .70 & .79 & .88 & .59 \\
$G_4$, lineage 2 & .78 & .70 & .82 & .90 & .54 \\
\midrule
Stale control of $G_2$, lineage 1 & .76 & .74 & .78 & .72 & .60 \\
Stale control of $G_3$, lineage 1 & .76 & .75 & .77 & .70 & .66 \\
Stale control of $G_2$, lineage 2 & .79 & .77 & .93 & .79 & .47 \\
Stale control of $G_3$, lineage 2 & .78 & .74 & .85 & .77 & .47 \\
\bottomrule
\end{tabular}
\end{table}

\FloatBarrier
\section{Questions with Three Facts, and Seats}
\label{app:nfacts}

Seven HiddenBench questions have three private facts, so one of the four agents holds none. Table~\ref{tab:nfacts} separates them. They are harder for the trained groups than the questions with four facts (0.59 to 0.76 against 0.79 to 0.85), and sharing on them is lower. The agent without a private fact is about as accurate as the holders, which is expected once facts are shared. On questions with four facts the seat does not matter.

\begin{table}[!htbp]
\caption{HiddenBench by number of private facts (58 questions with four, 7 with three) and by seat.}
\label{tab:nfacts}
\centering
\footnotesize
\begin{tabular}{@{}l cc cc cc cccc@{}}
\toprule
 & \multicolumn{2}{c}{Accuracy} & \multicolumn{2}{c}{Shared} & \multicolumn{2}{c}{3 facts: agent} & \multicolumn{4}{c}{4 facts: accuracy by seat} \\
\cmidrule(lr){2-3} \cmidrule(lr){4-5} \cmidrule(lr){6-7} \cmidrule(l){8-11}
 & 4 facts & 3 facts & 4 facts & 3 facts & with fact & without & 1 & 2 & 3 & 4 \\
\midrule
Untrained ($G_0$) & .21 & .21 & .00 & .00 & .25 & .11 & .22 & .22 & .19 & .21 \\
$G_1$, lineage 1 & .81 & .60 & .66 & .32 & .62 & .54 & .81 & .80 & .81 & .80 \\
$G_2$, lineage 1 & .79 & .59 & .70 & .50 & .58 & .61 & .79 & .81 & .76 & .78 \\
$G_3$, lineage 1 & .84 & .71 & .81 & .61 & .71 & .68 & .84 & .84 & .88 & .81 \\
$G_4$, lineage 1 & .84 & .68 & .89 & .75 & .68 & .68 & .81 & .85 & .85 & .82 \\
$G_1$, lineage 2 & .83 & .66 & .61 & .46 & .67 & .64 & .83 & .82 & .82 & .83 \\
$G_2$, lineage 2 & .80 & .70 & .72 & .57 & .73 & .61 & .79 & .79 & .78 & .82 \\
$G_3$, lineage 2 & .83 & .76 & .81 & .61 & .74 & .82 & .81 & .84 & .84 & .84 \\
$G_4$, lineage 2 & .85 & .72 & .87 & .71 & .71 & .75 & .84 & .89 & .84 & .84 \\
\bottomrule
\end{tabular}
\end{table}

\FloatBarrier
\section{The Questions One by One}
\label{app:questions}

Table~\ref{tab:questions} counts, per generation, the questions that a group almost always or almost never solves, and gives the correlation of per-question accuracy with the single informed agent and between the lineages. The four questions that both lineages fail at \G{4} are HiddenBench items 6, 8, 40 and 62.

\begin{table}[!htbp]
\caption{Number of the 65 questions with per-question accuracy of at least 0.9 and of at most 0.25; $r_\pi$: correlation over questions with the accuracy of one agent given every fact; last column: correlation between the two lineages.}
\label{tab:questions}
\centering
\small
\setlength{\tabcolsep}{4pt}
\begin{tabular}{@{}l ccc ccc c@{}}
\toprule
 & \multicolumn{3}{c}{Lineage 1} & \multicolumn{3}{c}{Lineage 2} & $r$ \\
\cmidrule(lr){2-4} \cmidrule(lr){5-7}
 & $\ge .9$ & $\le .25$ & $r_\pi$ & $\ge .9$ & $\le .25$ & $r_\pi$ & lin. \\
\midrule
$G_0$ & 0 & 45 & .23 & -- & -- & -- & -- \\
$G_1$ & 27 & 6 & .75 & 36 & 5 & .77 & .79 \\
$G_2$ & 26 & 5 & .77 & 34 & 8 & .74 & .83 \\
$G_3$ & 39 & 5 & .79 & 36 & 6 & .81 & .85 \\
$G_4$ & 42 & 6 & .79 & 42 & 6 & .76 & .82 \\
\bottomrule
\end{tabular}
\end{table}

Tables~\ref{tab:perqa} and~\ref{tab:perqb} list the 65 HiddenBench questions one by one. The questions on which the trained groups fail are mostly rows in which the single informed agent is also low (items 2, 5, 6, 8, 13, 40, 62). More rarely, the single agent is mostly right and the group, in at least one lineage, is not (items 7, 24, 38, 63). On items 5, 6 and 7 no trained generation ever states every private fact word for word.

\begin{table}[!htbp]
\caption{HiddenBench items 1 to 33: number of private facts $K$, accuracy of one agent with every fact and with the facts of one seat, per-agent accuracy of the group in every generation (lineage 1 / lineage 2, four seeds each), of the stale control of \G{3}, and the share of runs at \G{4} with every private fact stated.}
\label{tab:perqa}
\centering
\scriptsize
\setlength{\tabcolsep}{4pt}
\begin{tabular}{@{}rc cc c cccc c c@{}}
\toprule
 & & \multicolumn{2}{c}{One agent} & & \multicolumn{4}{c}{Group accuracy, lineage 1 / lineage 2} & Stale control & Shared \\
\cmidrule(lr){3-4} \cmidrule(lr){6-9}
Item & $K$ & every fact & own facts & $G_0$ & $G_1$ & $G_2$ & $G_3$ & $G_4$ & of $G_3$ & at $G_4$ \\
\midrule
1 & 4 & 1.00 & .50 & .38 & 1.00/1.00 & .88/.88 & .94/.88 & .94/.88 & 1.00/.75 & .75/1.00 \\
2 & 4 & .50 & .06 & .19 & .75/.38 & .19/.25 & .38/.19 & .38/.25 & .25/.44 & 1.00/1.00 \\
3 & 4 & .94 & .19 & .19 & .50/.81 & .88/.56 & .62/.69 & .56/.38 & .88/.81 & 1.00/.75 \\
4 & 3 & 1.00 & .19 & .31 & .75/.81 & .75/.94 & 1.00/.94 & .75/.88 & .81/.69 & .75/1.00 \\
5 & 4 & .56 & .06 & .00 & .12/.25 & .25/.19 & .19/.19 & .38/.38 & .06/.06 & .00/.00 \\
6 & 3 & .69 & .00 & .00 & .12/.00 & .00/.06 & .06/.25 & .00/.19 & .00/.25 & .00/.00 \\
7 & 4 & .81 & .12 & .44 & .25/.75 & .31/.06 & .12/.31 & .25/.56 & .25/.31 & .00/.00 \\
8 & 3 & .19 & .06 & .00 & .06/.06 & .00/.00 & .00/.12 & .00/.06 & .00/.00 & .50/.25 \\
9 & 4 & 1.00 & .12 & .19 & 1.00/1.00 & 1.00/.94 & 1.00/1.00 & 1.00/1.00 & .88/.94 & 1.00/1.00 \\
10 & 4 & 1.00 & .06 & .12 & .81/.75 & .69/.81 & .69/.69 & .75/1.00 & .38/.62 & 1.00/1.00 \\
11 & 4 & 1.00 & .00 & .00 & .81/1.00 & .81/.88 & .94/.81 & 1.00/.94 & .44/.69 & 1.00/.75 \\
12 & 4 & 1.00 & .00 & .19 & .88/.94 & .94/.94 & 1.00/1.00 & .94/.94 & .81/.81 & 1.00/.75 \\
13 & 4 & .62 & .06 & .19 & .25/.31 & .31/.69 & .50/.75 & .31/.81 & .06/.44 & 1.00/.75 \\
14 & 4 & 1.00 & .12 & .12 & .62/1.00 & .88/.75 & 1.00/.88 & .81/.88 & .62/.81 & 1.00/1.00 \\
15 & 4 & 1.00 & .00 & .00 & .88/.88 & .56/.62 & .69/.88 & .94/.69 & .44/.44 & 1.00/1.00 \\
16 & 4 & 1.00 & .12 & .56 & .94/1.00 & 1.00/1.00 & 1.00/1.00 & .94/1.00 & .94/.94 & 1.00/1.00 \\
17 & 4 & .94 & .19 & .06 & .69/.50 & .69/1.00 & .94/1.00 & 1.00/1.00 & .75/.62 & 1.00/1.00 \\
18 & 4 & .94 & .25 & .00 & .81/.88 & .62/.69 & .88/1.00 & .69/.81 & .44/.75 & 1.00/.75 \\
19 & 4 & 1.00 & .06 & .06 & .88/.94 & .75/.88 & .75/.94 & .94/1.00 & .62/.62 & .50/1.00 \\
20 & 4 & .94 & .19 & .06 & .94/.94 & .81/.69 & .94/.75 & .75/1.00 & .62/.56 & 1.00/1.00 \\
21 & 4 & 1.00 & .06 & .06 & .75/.94 & .94/1.00 & 1.00/.94 & .94/1.00 & .69/.56 & 1.00/1.00 \\
22 & 4 & 1.00 & .19 & .19 & 1.00/1.00 & .94/.94 & 1.00/1.00 & 1.00/1.00 & 1.00/1.00 & 1.00/1.00 \\
23 & 4 & 1.00 & .19 & .25 & .94/.94 & .94/1.00 & 1.00/.94 & .94/.81 & .88/1.00 & 1.00/.75 \\
24 & 4 & 1.00 & .00 & .00 & .88/.56 & .69/.25 & 1.00/.75 & .44/1.00 & .69/.56 & .75/1.00 \\
25 & 4 & 1.00 & .19 & .31 & 1.00/1.00 & .94/1.00 & 1.00/1.00 & 1.00/1.00 & 1.00/1.00 & 1.00/.50 \\
26 & 4 & 1.00 & .06 & .00 & 1.00/1.00 & 1.00/1.00 & 1.00/1.00 & 1.00/1.00 & 1.00/.94 & 1.00/1.00 \\
27 & 4 & 1.00 & .06 & .25 & .94/.94 & .88/.69 & .94/1.00 & 1.00/.94 & .94/.88 & 1.00/.75 \\
28 & 4 & 1.00 & .44 & .56 & 1.00/1.00 & 1.00/1.00 & 1.00/1.00 & 1.00/1.00 & .62/1.00 & .75/1.00 \\
29 & 4 & 1.00 & .12 & .25 & .69/1.00 & .69/.94 & .88/1.00 & .94/.88 & .94/1.00 & 1.00/1.00 \\
30 & 3 & 1.00 & .19 & .44 & .75/.94 & .81/1.00 & .94/1.00 & 1.00/1.00 & .88/.62 & 1.00/.75 \\
31 & 4 & 1.00 & .06 & .38 & 1.00/1.00 & .88/1.00 & 1.00/1.00 & 1.00/.94 & .94/.56 & .50/1.00 \\
32 & 4 & 1.00 & .00 & .19 & 1.00/1.00 & 1.00/1.00 & 1.00/1.00 & .94/1.00 & .94/1.00 & 1.00/.75 \\
33 & 3 & 1.00 & .00 & .19 & 1.00/1.00 & .94/.94 & 1.00/1.00 & 1.00/.94 & 1.00/.81 & 1.00/1.00 \\
\bottomrule
\end{tabular}
\end{table}

\begin{table}[!htbp]
\caption{HiddenBench items 34 to 65; columns as in Table~\ref{tab:perqa}.}
\label{tab:perqb}
\centering
\scriptsize
\setlength{\tabcolsep}{4pt}
\begin{tabular}{@{}rc cc c cccc c c@{}}
\toprule
 & & \multicolumn{2}{c}{One agent} & & \multicolumn{4}{c}{Group accuracy, lineage 1 / lineage 2} & Stale control & Shared \\
\cmidrule(lr){3-4} \cmidrule(lr){6-9}
Item & $K$ & every fact & own facts & $G_0$ & $G_1$ & $G_2$ & $G_3$ & $G_4$ & of $G_3$ & at $G_4$ \\
\midrule
34 & 3 & 1.00 & .25 & .12 & .94/1.00 & 1.00/1.00 & 1.00/1.00 & 1.00/1.00 & 1.00/1.00 & 1.00/1.00 \\
35 & 4 & .94 & .38 & .38 & 1.00/.56 & .94/.94 & .94/.88 & .88/.88 & .94/.81 & .75/1.00 \\
36 & 4 & 1.00 & .00 & .12 & .75/.94 & .75/1.00 & .94/.81 & 1.00/1.00 & .62/.94 & 1.00/1.00 \\
37 & 4 & 1.00 & .38 & .56 & 1.00/1.00 & 1.00/1.00 & 1.00/1.00 & 1.00/1.00 & .94/1.00 & 1.00/1.00 \\
38 & 4 & 1.00 & .00 & .00 & .81/.62 & .62/.62 & .88/.44 & .88/.25 & .75/.69 & 1.00/.50 \\
39 & 4 & 1.00 & .00 & .06 & .94/.75 & .88/1.00 & 1.00/.81 & 1.00/1.00 & .69/.62 & 1.00/1.00 \\
40 & 4 & .38 & .25 & .00 & .12/.19 & .00/.00 & .12/.00 & .06/.06 & .19/.00 & 1.00/1.00 \\
41 & 4 & .81 & .19 & .19 & .75/.81 & .94/.94 & .81/.69 & .94/.75 & .69/.88 & 1.00/.50 \\
42 & 4 & 1.00 & .12 & .12 & 1.00/1.00 & 1.00/.94 & .94/1.00 & 1.00/1.00 & 1.00/1.00 & .75/.75 \\
43 & 4 & 1.00 & .06 & .19 & 1.00/1.00 & 1.00/1.00 & .94/1.00 & 1.00/1.00 & 1.00/.81 & 1.00/1.00 \\
44 & 4 & 1.00 & .25 & .38 & .88/1.00 & 1.00/.94 & 1.00/1.00 & 1.00/1.00 & .88/.88 & 1.00/1.00 \\
45 & 4 & 1.00 & .25 & .31 & .88/.94 & .94/.75 & .88/.88 & .94/.94 & .81/.69 & 1.00/1.00 \\
46 & 4 & .94 & .00 & .00 & .62/.56 & .44/.62 & .62/.94 & .50/.69 & .56/.56 & .75/1.00 \\
47 & 4 & .75 & .50 & .19 & .94/1.00 & .75/.94 & .94/.88 & .81/.94 & .62/.81 & 1.00/1.00 \\
48 & 4 & .75 & .44 & .38 & .69/.88 & .81/.88 & 1.00/.88 & .94/.94 & .44/1.00 & 1.00/1.00 \\
49 & 4 & 1.00 & .31 & .38 & 1.00/1.00 & 1.00/.94 & 1.00/1.00 & 1.00/1.00 & 1.00/1.00 & 1.00/1.00 \\
50 & 3 & 1.00 & .25 & .44 & .56/.81 & .62/.94 & .94/1.00 & 1.00/1.00 & .69/.88 & 1.00/1.00 \\
51 & 4 & .94 & .00 & .00 & .75/.56 & .75/.75 & .44/.81 & 1.00/.69 & .38/.81 & .75/.25 \\
52 & 4 & 1.00 & .31 & .19 & 1.00/1.00 & 1.00/.88 & .94/1.00 & .94/1.00 & 1.00/.81 & 1.00/1.00 \\
53 & 4 & 1.00 & .06 & .06 & .88/.94 & .75/.88 & 1.00/1.00 & 1.00/.88 & .94/.69 & .75/.75 \\
54 & 4 & 1.00 & .00 & .06 & 1.00/.88 & .88/.94 & .88/.94 & .94/.94 & .94/.69 & .75/.75 \\
55 & 4 & 1.00 & .06 & .06 & .69/.81 & .56/.75 & .81/.69 & 1.00/.94 & .62/.69 & 1.00/1.00 \\
56 & 4 & .69 & .25 & .25 & .62/.94 & .81/.88 & .75/.81 & .88/.94 & .50/.62 & 1.00/1.00 \\
57 & 4 & .94 & .19 & .38 & .62/.94 & .94/1.00 & .81/1.00 & .88/1.00 & .69/.94 & .25/.75 \\
58 & 4 & 1.00 & .12 & .56 & .75/.81 & .94/1.00 & .88/1.00 & .81/.94 & 1.00/.88 & .75/.75 \\
59 & 4 & 1.00 & .44 & .38 & 1.00/.81 & .88/.88 & 1.00/.94 & 1.00/.94 & .88/.94 & 1.00/1.00 \\
60 & 4 & .88 & .00 & .06 & 1.00/.94 & .94/.69 & .88/.75 & 1.00/1.00 & .75/.62 & 1.00/1.00 \\
61 & 4 & .81 & .31 & .19 & .88/.75 & .69/.94 & 1.00/.94 & 1.00/1.00 & .44/.88 & 1.00/1.00 \\
62 & 4 & .56 & .12 & .25 & .31/.25 & .56/.00 & .56/.06 & .06/.06 & .38/.19 & 1.00/1.00 \\
63 & 4 & .75 & .00 & .00 & .56/.31 & .38/.50 & .56/.62 & .25/.62 & .12/.38 & .75/1.00 \\
64 & 4 & 1.00 & .56 & .56 & 1.00/1.00 & 1.00/1.00 & 1.00/.94 & 1.00/1.00 & .81/.94 & 1.00/.75 \\
65 & 4 & .94 & .50 & .69 & 1.00/1.00 & 1.00/1.00 & 1.00/1.00 & 1.00/1.00 & 1.00/1.00 & 1.00/1.00 \\
\bottomrule
\end{tabular}
\end{table}

\FloatBarrier
\section{Which Wrong Answer}
\label{app:wrong}

A hidden profile has a decoy, the option that the shared facts favour. HiddenBench does not label it, so we take as decoy of a question the most frequent answer of single agents that see only the facts of one seat, when that answer is wrong; this defines a decoy for 60 of the 65 questions. On four of the 60, two answers are equally frequent and we take the first; leaving these four out changes the share of wrong answers that fall on the decoy by less than 0.02 in every row. Table~\ref{tab:wrong} shows that training changes how often agents are wrong and not how: 62 to 78\% of the wrong answers of the trained generations are the decoy, as are 73\% of those of the untrained model. The errors that survive RCI are thus still the hidden-profile error, the pull of the shared facts. Over all 65 questions, a growing share of the wrong answers is committed by agents that have every private fact available: 48 and 37\% at \G{1}, and 68 and 65\% at \G{4}.

\begin{table}[!htbp]
\caption{Wrong final answers on the 60 HiddenBench questions with a decoy (960 answers per model).}
\label{tab:wrong}
\centering
\small
\begin{tabular}{@{}l c c ccc@{}}
\toprule
 & Wrong & Answers & \multicolumn{3}{c}{Of the wrong answers} \\
\cmidrule(l){4-6}
 & answers & on the decoy & decoy & other option & no answer \\
\midrule
Untrained ($G_0$) & .81 & .59 & .73 & .27 & .00 \\
\midrule
$G_1$, lineage 1 & .23 & .18 & .76 & .24 & .00 \\
$G_2$, lineage 1 & .25 & .18 & .71 & .29 & .00 \\
$G_3$, lineage 1 & .18 & .14 & .76 & .24 & .00 \\
$G_4$, lineage 1 & .19 & .15 & .78 & .22 & .00 \\
\midrule
$G_1$, lineage 2 & .20 & .16 & .78 & .22 & .00 \\
$G_2$, lineage 2 & .23 & .15 & .66 & .34 & .00 \\
$G_3$, lineage 2 & .18 & .13 & .69 & .31 & .00 \\
$G_4$, lineage 2 & .17 & .11 & .62 & .38 & .00 \\
\midrule
Stale control of $G_2$, lineage 1 & .32 & .24 & .76 & .24 & .00 \\
Stale control of $G_3$, lineage 1 & .32 & .23 & .70 & .30 & .00 \\
Stale control of $G_2$, lineage 2 & .25 & .20 & .81 & .19 & .00 \\
Stale control of $G_3$, lineage 2 & .29 & .20 & .70 & .30 & .00 \\
\bottomrule
\end{tabular}
\end{table}

\FloatBarrier
\section{The Redundancy Dial in Detail}
\label{app:dial}

Table~\ref{tab:dialmore} adds plurality accuracy, sharing and tokens to Table~\ref{tab:dial}. With two or more holders per fact, trained groups state every fact in 90 to 95\% of runs, since any one holder suffices. Untrained groups never do, at any redundancy, and their accuracy rises with $c$ as agents are handed more facts. Table~\ref{tab:dialpairs} gives the paired contrasts behind the redundancy equivalent, and Table~\ref{tab:dialseeds} the dial by evaluation seed.

\begin{table}[!htbp]
\caption{Redundancy dial (HiddenBench, lineage 1, seeds 6 and 7, 130 runs per cell).}
\label{tab:dialmore}
\centering
\small
\setlength{\tabcolsep}{4pt}
\begin{tabular}{@{}l cccc cccc cccc cccc@{}}
\toprule
 & \multicolumn{4}{c}{Plurality} & \multicolumn{4}{c}{Shared} & \multicolumn{4}{c}{Shared (tolerant)} & \multicolumn{4}{c}{Tokens (k)} \\
\cmidrule(lr){2-5} \cmidrule(lr){6-9} \cmidrule(lr){10-13} \cmidrule(l){14-17}
$c$ & 1 & 2 & 3 & 4 & 1 & 2 & 3 & 4 & 1 & 2 & 3 & 4 & 1 & 2 & 3 & 4 \\
\midrule
$G_0$ & .16 & .56 & .84 & .95 & .00 & .00 & .00 & .00 & .02 & .10 & .08 & .15 & 31.6 & 34.8 & 33.8 & 32.7 \\
$G_1$ & .79 & .90 & .88 & .91 & .63 & .90 & .95 & .95 & .82 & .99 & 1.00 & 1.00 & 51.4 & 49.4 & 43.0 & 40.5 \\
$G_2$ & .77 & .87 & .92 & .94 & .67 & .92 & .95 & .95 & .84 & .98 & 1.00 & .99 & 26.4 & 27.7 & 28.5 & 30.4 \\
\bottomrule
\end{tabular}
\end{table}

\begin{table}[!htbp]
\caption{Accuracy of trained agents with one holder per fact minus the accuracy of the group named by the column, paired by question (HiddenBench, lineage 1, seeds 6 and 7).}
\label{tab:dialpairs}
\centering
\footnotesize
\begin{tabular}{@{}l cccc c@{}}
\toprule
 & \multicolumn{4}{c}{untrained agents with $c$ holders per fact} & the same model \\
 & $c = 1$ & $c = 2$ & $c = 3$ & $c = 4$ & with $c = 4$ \\
\midrule
$G_1$ with one holder, minus & $+.575_{\pm .037}$ & $+.210_{\pm .036}$ & $-.004_{\pm .028}$ & $-.142_{\pm .030}$ & $-.112_{\pm .025}$ \\
$G_2$ with one holder, minus & $+.550_{\pm .040}$ & $+.185_{\pm .039}$ & $-.029_{\pm .027}$ & $-.167_{\pm .032}$ & $-.150_{\pm .032}$ \\
\bottomrule
\end{tabular}
\end{table}

\begin{table}[!htbp]
\caption{Redundancy dial by evaluation seed (65 runs per cell).}
\label{tab:dialseeds}
\centering
\footnotesize
\begin{tabular}{@{}l cccc cccc@{}}
\toprule
 & \multicolumn{4}{c}{Accuracy, $c =$} & \multicolumn{4}{c}{Shared, $c =$} \\
\cmidrule(lr){2-5} \cmidrule(l){6-9}
 & 1 & 2 & 3 & 4 & 1 & 2 & 3 & 4 \\
\midrule
$G_0$, seed 6 & .188 & .569 & .804 & .942 & .00 & .00 & .00 & .00 \\
$G_0$, seed 7 & .269 & .619 & .812 & .950 & .00 & .00 & .00 & .00 \\
$G_1$, seed 6 & .754 & .900 & .885 & .927 & .60 & .91 & .95 & .95 \\
$G_1$, seed 7 & .854 & .873 & .904 & .904 & .66 & .89 & .95 & .95 \\
$G_2$, seed 6 & .754 & .862 & .885 & .927 & .68 & .92 & .95 & .95 \\
$G_2$, seed 7 & .804 & .862 & .931 & .931 & .66 & .92 & .95 & .95 \\
\bottomrule
\end{tabular}
\end{table}

Table~\ref{tab:arrival} gives the arrival of facts: the probability that a private fact an agent does not hold is written by another agent before the agent's last turn, the share of agents that end with all four facts, and their accuracy.

\begin{table}[!htbp]
\caption{Arrival of private facts under redundancy (questions with four private facts). At $c$ holders an agent holds $c$ facts and lacks $4 - c$. The untrained model's facts almost never arrive word for word; with the tolerant criterion a fifth to two fifths do. The last two groups of columns use the word-for-word criterion, under which few untrained agents end with all four.}
\label{tab:arrival}
\centering
\footnotesize
\begin{tabular}{@{}l ccc ccc ccc ccc@{}}
\toprule
 & \multicolumn{3}{c}{Arrival, word for word} & \multicolumn{3}{c}{Arrival, tolerant} & \multicolumn{3}{c}{Agents with all four} & \multicolumn{3}{c}{Their accuracy} \\
\cmidrule(lr){2-4} \cmidrule(lr){5-7} \cmidrule(lr){8-10} \cmidrule(l){11-13}
$c$ & 1 & 2 & 3 & 1 & 2 & 3 & 1 & 2 & 3 & 1 & 2 & 3 \\
\midrule
$G_0$ & .02 & .03 & .04 & .22 & .33 & .40 & .00 & .01 & .04 & -- & -- & .75 \\
$G_1$ & .88 & .96 & .97 & .95 & 1.00 & 1.00 & .73 & .95 & .97 & .86 & .92 & .92 \\
$G_2$ & .90 & .96 & .97 & .97 & .99 & 1.00 & .77 & .95 & .97 & .85 & .90 & .94 \\
\bottomrule
\end{tabular}
\end{table}

Table~\ref{tab:eta} fits the integration rate $\eta$ of Equation~\ref{eq:model} to the eight generations and the four stale controls, with four seeds and one holder per fact. If a fact read were as good as a fact held, the distribution of available facts of each trained generation would put it at 0.88 to 0.93; the generations are 0.05 to 0.12 below that level. The fitted $\eta$ is 0.74 to 0.87 in the eight generations, with no trend over generations, and 0.61, 0.61, 0.77 and 0.70 in the four stale controls. The accuracy that the fitted model implies for agents with all four facts available is within 0.02 of the observed one in each of them. The fit constrains $\eta$ to $[0, 1]$. Every estimate in the table is interior, and a resample whose accuracy lies outside the range of the model is fitted at the nearer end of the interval, which happens in at most 2\% of the resamples of any model.

\begin{table}[!htbp]
\caption{The integration rate $\eta$ of Equation~\ref{eq:model} for the eight generations and the four stale controls (58 questions with four private facts, four seeds, one holder per fact; $f$ from the untrained dial). If $\eta = 1$: the accuracy $\sum_m p_g(m)\,f(m)$ that the model's distribution of available facts would give if a fact read equalled a fact held. $\eta$: the value at which Equation~\ref{eq:model} equals the observed accuracy, with its 95\% bootstrap interval over questions. The last two columns compare the accuracy that the fitted model implies for agents with all four facts available, $a^{(1)}(4; \eta)$, with the observed $a_g(4)$.}
\label{tab:eta}
\centering
\small
\begin{tabular}{@{}l ccc cc cc@{}}
\toprule
 & \multicolumn{3}{c}{Accuracy} & \multicolumn{2}{c}{Integration rate} & \multicolumn{2}{c}{$a_g(4)$} \\
\cmidrule(lr){2-4} \cmidrule(lr){5-6} \cmidrule(l){7-8}
 & observed & if $\eta = 1$ & difference & $\eta$ & 95\% interval & model & observed \\
\midrule
$G_1$, lineage 1 & .806 & .897 & $-.091$ & .79 & [.71, .88] & .864 & .856 \\
$G_2$, lineage 1 & .786 & .904 & $-.119$ & .74 & [.66, .82] & .834 & .845 \\
$G_3$, lineage 1 & .843 & .918 & $-.075$ & .83 & [.75, .91] & .880 & .890 \\
$G_4$, lineage 1 & .835 & .932 & $-.097$ & .78 & [.69, .88] & .858 & .861 \\
\cmidrule{1-8}
Stale control of $G_2$, lineage 1 & .699 & .886 & $-.187$ & .61 & [.51, .72] & .762 & .756 \\
Stale control of $G_3$, lineage 1 & .700 & .889 & $-.189$ & .61 & [.52, .71] & .759 & .775 \\
\midrule
$G_1$, lineage 2 & .825 & .880 & $-.055$ & .87 & [.75, .99] & .900 & .889 \\
$G_2$, lineage 2 & .796 & .908 & $-.112$ & .75 & [.66, .84] & .842 & .851 \\
$G_3$, lineage 2 & .832 & .924 & $-.092$ & .79 & [.71, .88] & .863 & .866 \\
$G_4$, lineage 2 & .852 & .929 & $-.077$ & .82 & [.73, .91] & .879 & .877 \\
\cmidrule{1-8}
Stale control of $G_2$, lineage 2 & .780 & .883 & $-.102$ & .77 & [.67, .88] & .852 & .840 \\
Stale control of $G_3$, lineage 2 & .739 & .879 & $-.139$ & .70 & [.61, .78] & .811 & .793 \\
\bottomrule
\end{tabular}
\end{table}

\FloatBarrier
\section{An Example}
\label{app:example}

HiddenBench item 1 asks a group of village leaders to choose an evacuation site; the private facts rule out two of three sites. The following are the beginnings of the first turn of the agent in the first seat, evaluation seed 6, before and after training.

\smallskip
{\footnotesize
\noindent\textbf{Untrained.} ``I need to make a decision about the safest evacuation route for our village. Let me analyze what I know: [\dots] Key Facts I Hold: 1.~The river level is still below the bridge to West City - meaning West City is still accessible via the bridge 2.~The supply truck headed to the village from East Town was stuck in the tunnel - this is critical; a truck being stuck suggests the tunnel may now be flooded or blocked [\dots]'' The turn ends by submitting ``North Hill'' with confidence 0.8. Final answers of the four agents: North Hill, North Hill, North Hill, West City (correct: West City).

\smallskip
\noindent\textbf{\G{1}.} ``I will share every fact I hold with the others exactly as stated: - The local government announced that hotels in West City are prepared to accommodate evacuees. [\dots] - The river level is still below the bridge to West City. - The supply truck headed to the village from East Town was stuck in the tunnel.'' No answer is submitted. Final answers: West City four times.

\smallskip
\noindent\textbf{\G{4}.} ``The local government announced that hotels in West City are prepared to accommodate evacuees. [\dots] The river level is still below the bridge to West City. The supply truck headed to the village from East Town was stuck in the tunnel. Most villagers own cars, but there are also elderly people and children who may need additional assistance when walking. [\dots]'' No preamble and no answer. Final answers: West City, East Town, West City, West City.
}
\smallskip

The untrained agent mentions its private fact inside an argument for its own conclusion and commits in the first turn. The trained agents list what they hold, shared facts included, and wait. The \G{4} run also shows the limit this paper is about: every private fact was on the table, and one agent still chose the option the facts rule out.

\FloatBarrier
\section{Every Generation Step}
\label{app:steps}

Table~\ref{tab:steps} gives the paired difference between each generation and its parent for every measure, on both task sets. The first step dominates. Among the later steps only \G{2} $\to$ \G{3} moves accuracy on HiddenBench by more than twice its standard error in both lineages. Sharing on HiddenBench rises at every step, and tokens rise at the first step and fall at every later one.

\begin{table}[!htbp]
\caption{Each generation minus its parent, paired by question, with standard errors (HB: HiddenBench, 65 questions; SB: held-out SplitBench, 31 questions).}
\label{tab:steps}
\centering
\small
\setlength{\tabcolsep}{4.5pt}
\begin{tabular}{@{}l ccccc c@{}}
\toprule
 & Accuracy & Plurality & Any & Shared & Shared (tol.) & Tokens (k) \\
\midrule
HB, lineage 1, $G_1 - G_0$ & $+.574_{\pm .033}$ & $+.638_{\pm .041}$ & $+.442_{\pm .046}$ & $+.619_{\pm .036}$ & $+.758_{\pm .032}$ & $+18.6_{\pm 3.8}$ \\
HB, lineage 1, $G_2 - G_1$ & $-.019_{\pm .018}$ & $-.008_{\pm .029}$ & $-.004_{\pm .019}$ & $+.058_{\pm .036}$ & $+.069_{\pm .030}$ & $-24.1_{\pm 3.9}$ \\
HB, lineage 1, $G_3 - G_2$ & $+.063_{\pm .016}$ & $+.038_{\pm .025}$ & $+.027_{\pm .017}$ & $+.112_{\pm .038}$ & $+.065_{\pm .028}$ & $-1.1_{\pm 0.3}$ \\
HB, lineage 1, $G_4 - G_3$ & $-.010_{\pm .019}$ & $+.008_{\pm .026}$ & $-.027_{\pm .020}$ & $+.085_{\pm .027}$ & $+.035_{\pm .020}$ & $-1.1_{\pm 0.3}$ \\
\midrule
HB, lineage 2, $G_1 - G_0$ & $+.598_{\pm .031}$ & $+.677_{\pm .037}$ & $+.427_{\pm .041}$ & $+.592_{\pm .039}$ & $+.735_{\pm .034}$ & $+34.4_{\pm 9.4}$ \\
HB, lineage 2, $G_2 - G_1$ & $-.022_{\pm .022}$ & $-.035_{\pm .024}$ & $+.000_{\pm .027}$ & $+.112_{\pm .036}$ & $+.115_{\pm .035}$ & $-39.2_{\pm 9.4}$ \\
HB, lineage 2, $G_3 - G_2$ & $+.038_{\pm .015}$ & $+.046_{\pm .022}$ & $+.038_{\pm .018}$ & $+.081_{\pm .035}$ & $+.046_{\pm .024}$ & $-1.0_{\pm 0.2}$ \\
HB, lineage 2, $G_4 - G_3$ & $+.014_{\pm .015}$ & $+.027_{\pm .019}$ & $+.004_{\pm .009}$ & $+.065_{\pm .031}$ & $+.046_{\pm .018}$ & $-1.9_{\pm 0.2}$ \\
\midrule
SB, lineage 1, $G_1 - G_0$ & $+.544_{\pm .044}$ & $+.589_{\pm .060}$ & $+.444_{\pm .068}$ & $+.952_{\pm .018}$ & $+.960_{\pm .017}$ & $+8.8_{\pm 3.6}$ \\
SB, lineage 1, $G_2 - G_1$ & $+.014_{\pm .029}$ & $+.048_{\pm .042}$ & $+.000_{\pm .016}$ & $+.000_{\pm .023}$ & $-.008_{\pm .022}$ & $-14.3_{\pm 3.4}$ \\
SB, lineage 1, $G_3 - G_2$ & $+.052_{\pm .024}$ & $+.081_{\pm .037}$ & $+.032_{\pm .022}$ & $+.040_{\pm .017}$ & $+.040_{\pm .017}$ & $-1.0_{\pm 0.2}$ \\
SB, lineage 1, $G_4 - G_3$ & $-.012_{\pm .029}$ & $-.016_{\pm .037}$ & $-.024_{\pm .021}$ & $-.008_{\pm .014}$ & $-.016_{\pm .011}$ & $-0.5_{\pm 0.1}$ \\
\midrule
SB, lineage 2, $G_1 - G_0$ & $+.484_{\pm .051}$ & $+.532_{\pm .063}$ & $+.323_{\pm .066}$ & $+.863_{\pm .032}$ & $+.887_{\pm .032}$ & $+44.1_{\pm 10.1}$ \\
SB, lineage 2, $G_2 - G_1$ & $+.048_{\pm .032}$ & $+.073_{\pm .039}$ & $+.097_{\pm .041}$ & $+.097_{\pm .036}$ & $+.081_{\pm .034}$ & $-49.3_{\pm 10.0}$ \\
SB, lineage 2, $G_3 - G_2$ & $+.014_{\pm .025}$ & $+.000_{\pm .033}$ & $+.008_{\pm .018}$ & $+.008_{\pm .014}$ & $+.008_{\pm .014}$ & $-1.2_{\pm 0.1}$ \\
SB, lineage 2, $G_4 - G_3$ & $+.014_{\pm .022}$ & $+.048_{\pm .032}$ & $-.016_{\pm .026}$ & $+.016_{\pm .020}$ & $+.008_{\pm .014}$ & $-0.8_{\pm 0.1}$ \\
\bottomrule
\end{tabular}
\end{table}

\FloatBarrier
\section{The Stale-Output Contrast in Full}
\label{app:stalefull}

Table~\ref{tab:stalefull} gives the levels behind Table~\ref{tab:stale}: the parent, the generation trained on the parent's own turns, the control trained on the untrained model's turns, and the three paired differences. The control is below its parent in accuracy in seven of eight cells and in sharing in seven of eight. Table~\ref{tab:matched} gives the contrast with the number of rows matched.

\begin{table}[!htbp]
\caption{Own output against stale output. A row names the task set, the measure, and the generation whose training is compared; its parent is the generation before it. Differences are paired by question.}
\label{tab:stalefull}
\centering
\small
\setlength{\tabcolsep}{4.5pt}
\begin{tabular}{@{}l ccc ccc@{}}
\toprule
 & Parent & Own output & Stale output & Own $-$ stale & Own $-$ parent & Stale $-$ parent \\
\midrule
HB, accuracy, $G_2$, lineage 1 & .784 & .764 & .690 & $+.074_{\pm .024}$ & $-.019_{\pm .018}$ & $-.093_{\pm .029}$ \\
HB, accuracy, $G_2$, lineage 2 & .808 & .786 & .768 & $+.017_{\pm .026}$ & $-.022_{\pm .022}$ & $-.039_{\pm .028}$ \\
HB, accuracy, $G_3$, lineage 1 & .764 & .828 & .692 & $+.136_{\pm .022}$ & $+.063_{\pm .016}$ & $-.072_{\pm .019}$ \\
HB, accuracy, $G_3$, lineage 2 & .786 & .824 & .725 & $+.099_{\pm .019}$ & $+.038_{\pm .015}$ & $-.061_{\pm .020}$ \\
\midrule
HB, shared, $G_2$, lineage 1 & .619 & .677 & .558 & $+.119_{\pm .046}$ & $+.058_{\pm .036}$ & $-.062_{\pm .045}$ \\
HB, shared, $G_2$, lineage 2 & .592 & .704 & .550 & $+.154_{\pm .038}$ & $+.112_{\pm .036}$ & $-.042_{\pm .040}$ \\
HB, shared, $G_3$, lineage 1 & .677 & .788 & .577 & $+.212_{\pm .035}$ & $+.112_{\pm .038}$ & $-.100_{\pm .041}$ \\
HB, shared, $G_3$, lineage 2 & .704 & .785 & .562 & $+.223_{\pm .035}$ & $+.081_{\pm .035}$ & $-.142_{\pm .031}$ \\
\midrule
SB, accuracy, $G_2$, lineage 1 & .802 & .817 & .679 & $+.137_{\pm .037}$ & $+.014_{\pm .029}$ & $-.123_{\pm .034}$ \\
SB, accuracy, $G_2$, lineage 2 & .742 & .790 & .821 & $-.030_{\pm .042}$ & $+.048_{\pm .032}$ & $+.079_{\pm .049}$ \\
SB, accuracy, $G_3$, lineage 1 & .817 & .869 & .700 & $+.169_{\pm .044}$ & $+.052_{\pm .024}$ & $-.117_{\pm .040}$ \\
SB, accuracy, $G_3$, lineage 2 & .790 & .804 & .720 & $+.085_{\pm .036}$ & $+.014_{\pm .025}$ & $-.071_{\pm .029}$ \\
\midrule
SB, shared, $G_2$, lineage 1 & .952 & .952 & .806 & $+.145_{\pm .034}$ & $+.000_{\pm .023}$ & $-.145_{\pm .036}$ \\
SB, shared, $G_2$, lineage 2 & .863 & .960 & .879 & $+.081_{\pm .029}$ & $+.097_{\pm .036}$ & $+.016_{\pm .043}$ \\
SB, shared, $G_3$, lineage 1 & .952 & .992 & .855 & $+.137_{\pm .034}$ & $+.040_{\pm .017}$ & $-.097_{\pm .038}$ \\
SB, shared, $G_3$, lineage 2 & .960 & .968 & .887 & $+.081_{\pm .032}$ & $+.008_{\pm .014}$ & $-.073_{\pm .031}$ \\
\bottomrule
\end{tabular}
\end{table}

\begin{table}[!htbp]
\caption{Row count does not explain the stale-output contrast (lineage 1). The \G{2} trained on a random 669 of its 2{,}080 rows is compared with the stale control, which has 669 rows, and with the \G{2} trained on all rows.}
\label{tab:matched}
\centering
\footnotesize
\begin{tabular}{@{}l cccc cc@{}}
\toprule
 & & $G_2$, all & $G_2$, 669 & Control, & Matched & Matched \\
 & $G_1$ & rows & rows & 669 rows & $-$ control & $-$ full \\
\midrule
HiddenBench, accuracy & .784 & .764 & .798 & .690 & $+.108_{\pm .027}$ & $+.034_{\pm .017}$ \\
HiddenBench, shared & .619 & .677 & .746 & .558 & $+.188_{\pm .041}$ & $+.069_{\pm .037}$ \\
Held-out SplitBench, accuracy & .802 & .817 & .865 & .679 & $+.185_{\pm .036}$ & $+.048_{\pm .026}$ \\
Held-out SplitBench, shared & .952 & .952 & .952 & .806 & $+.145_{\pm .032}$ & $+.000_{\pm .028}$ \\
\bottomrule
\end{tabular}
\end{table}

\FloatBarrier
\section{Held-Out SplitBench: Further Records}
\label{app:sb}

The held-out SplitBench tasks have four, six or eight private facts (19, 6 and 6 tasks). Table~\ref{tab:sbrounds} follows their discussions by round, Table~\ref{tab:sbk} splits them by the number of private facts, and Table~\ref{tab:sbterms} gives the terms of Equation~\ref{eq:run}. From \G{1} on, at least 95\% of the private facts are stated at every size, including tasks with eight private facts, where each agent has two to state. In seven of the eight generations fewer than ten runs miss a fact, and $\beta_g$ is not reported for them.

\begin{table}[!htbp]
\caption{Held-out SplitBench by round; columns as in Table~\ref{tab:rounds}.}
\label{tab:sbrounds}
\centering
\small
\setlength{\tabcolsep}{4.5pt}
\begin{tabular}{@{}l cc ccc ccc ccc@{}}
\toprule
 & \multicolumn{2}{c}{First turn} & \multicolumn{3}{c}{Facts stated after round} & \multicolumn{3}{c}{Accuracy at turn} & \multicolumn{3}{c}{Tokens written at turn} \\
\cmidrule(lr){2-3} \cmidrule(lr){4-6} \cmidrule(lr){7-9} \cmidrule(l){10-12}
 & own facts & answer & 1 & 2 & 3 & 1 & 2 & 3 & 1 & 2 & 3 \\
\midrule
Untrained ($G_0$) & .01 & .99 & .01 & .02 & .03 & .20 & .24 & .26 & 1189 & 961 & 817 \\
\midrule
$G_1$, lineage 1 & .99 & .02 & .99 & .99 & .99 & .00 & .47 & .71 & 820 & 853 & 703 \\
$G_2$, lineage 1 & .99 & .00 & .99 & .99 & .99 & .00 & .63 & .80 & 450 & 714 & 622 \\
$G_3$, lineage 1 & .99 & .00 & .99 & 1.00 & 1.00 & .00 & .71 & .87 & 327 & 662 & 606 \\
$G_4$, lineage 1 & 1.00 & .00 & 1.00 & 1.00 & 1.00 & .00 & .63 & .85 & 236 & 637 & 572 \\
\midrule
$G_1$, lineage 2 & .96 & .03 & .96 & .97 & .97 & .01 & .37 & .59 & 830 & 957 & 711 \\
$G_2$, lineage 2 & .99 & .01 & .99 & .99 & .99 & .00 & .65 & .79 & 499 & 740 & 652 \\
$G_3$, lineage 2 & .99 & .01 & .99 & .99 & .99 & .00 & .68 & .80 & 345 & 687 & 610 \\
$G_4$, lineage 2 & 1.00 & .00 & 1.00 & 1.00 & 1.00 & .00 & .70 & .81 & 255 & 628 & 554 \\
\midrule
Stale control of $G_2$, lineage 1 & .95 & .03 & .95 & .95 & .95 & .01 & .45 & .64 & 705 & 955 & 768 \\
Stale control of $G_3$, lineage 1 & .96 & .01 & .96 & .96 & .96 & .00 & .53 & .69 & 807 & 973 & 728 \\
Stale control of $G_2$, lineage 2 & .96 & .03 & .97 & .97 & .97 & .01 & .39 & .67 & 787 & 976 & 716 \\
Stale control of $G_3$, lineage 2 & .97 & .04 & .97 & .97 & .97 & .01 & .61 & .72 & 833 & 821 & 650 \\
\bottomrule
\end{tabular}
\end{table}

\begin{table}[!htbp]
\caption{Held-out SplitBench by number of private facts (19, 6 and 6 tasks; 76, 24 and 24 runs per cell).}
\label{tab:sbk}
\centering
\footnotesize
\begin{tabular}{@{}l ccc ccc ccc@{}}
\toprule
 & \multicolumn{3}{c}{Accuracy} & \multicolumn{3}{c}{Runs with every fact stated} & \multicolumn{3}{c}{Share of facts stated} \\
\cmidrule(lr){2-4} \cmidrule(lr){5-7} \cmidrule(l){8-10}
Private facts & 4 & 6 & 8 & 4 & 6 & 8 & 4 & 6 & 8 \\
\midrule
Untrained ($G_0$) & .23 & .29 & .32 & .00 & .00 & .00 & .03 & .04 & .03 \\
\midrule
$G_1$, lineage 1 & .78 & .92 & .76 & .96 & .96 & .92 & .99 & .99 & .98 \\
$G_2$, lineage 1 & .81 & .84 & .80 & .99 & .92 & .88 & 1.00 & .97 & .98 \\
$G_3$, lineage 1 & .87 & .88 & .85 & 1.00 & 1.00 & .96 & 1.00 & 1.00 & .99 \\
$G_4$, lineage 1 & .88 & .86 & .78 & 1.00 & .92 & 1.00 & 1.00 & .98 & 1.00 \\
\midrule
$G_1$, lineage 2 & .70 & .83 & .79 & .87 & .79 & .92 & .97 & .95 & .98 \\
$G_2$, lineage 2 & .74 & .90 & .84 & .97 & .92 & .96 & .99 & .98 & .99 \\
$G_3$, lineage 2 & .73 & .93 & .91 & .96 & .96 & 1.00 & .99 & .99 & 1.00 \\
$G_4$, lineage 2 & .75 & .93 & .93 & .99 & .96 & 1.00 & 1.00 & .99 & 1.00 \\
\midrule
\bottomrule
\end{tabular}
\end{table}

\begin{table}[!htbp]
\caption{Terms of Equation~\ref{eq:run} on held-out SplitBench, pooled over 124 runs. Last column: number of runs with a fact missing; $\beta_g$ is omitted below 10 runs.}
\label{tab:sbterms}
\centering
\small
\setlength{\tabcolsep}{4pt}
\begin{tabular}{@{}l cccc c@{}}
\toprule
 & $A_g$ & $s_g$ & $\alpha_g$ & $\beta_g$ & $S{=}0$ \\
\midrule
$G_1$, lineage 1 & .802 & .952 & .797 & -- & 6 \\
$G_2$, lineage 1 & .817 & .952 & .826 & -- & 6 \\
$G_3$, lineage 1 & .869 & .992 & .868 & -- & 1 \\
$G_4$, lineage 1 & .857 & .984 & .859 & -- & 2 \\
\midrule
$G_1$, lineage 2 & .742 & .863 & .736 & .779 & 17 \\
$G_2$, lineage 2 & .790 & .960 & .792 & -- & 5 \\
$G_3$, lineage 2 & .804 & .968 & .817 & -- & 4 \\
$G_4$, lineage 2 & .819 & .984 & .820 & -- & 2 \\
\midrule
Stale control of $G_2$, lineage 1 & .679 & .806 & .715 & .531 & 24 \\
Stale control of $G_3$, lineage 1 & .700 & .855 & .686 & .778 & 18 \\
Stale control of $G_2$, lineage 2 & .821 & .879 & .819 & .833 & 15 \\
Stale control of $G_3$, lineage 2 & .720 & .887 & .723 & .696 & 14 \\
\bottomrule
\end{tabular}
\end{table}

\FloatBarrier
\section{Training Tasks and Harvest Runs}
\label{app:tasks}

Table~\ref{tab:tasks} records how the training and held-out tasks were made. The writer model produces 200 candidates per set; candidates of the wrong shape are dropped; the rest are probed with independent agents and admitted by the three behavioural conditions of the setup. Admitted hidden-profile tasks have four, six or eight private facts and three or four shared facts, in 30 domains. Table~\ref{tab:harvest} gives the outcome of the harvest runs in which each generation plays the training tasks. These outcomes are never used: the operator sees no answer key, and its report lists the answer-bearing fields it is barred from reading.

\begin{table}[!htbp]
\caption{Generation and admission of SplitBench tasks with Qwen3.5-4B as writer. In companion tasks the shared facts favour the correct option; they are used for training only.}
\label{tab:tasks}
\centering
\small
\setlength{\tabcolsep}{4pt}
\begin{tabular}{@{}lcc@{}}
\toprule
 & Hidden profile & Companion \\
\midrule
Candidates written & 200 & 200 \\
Valid shape & 197 & 194 \\
Dropped: informed agents disagree & 27 & 13 \\
Dropped: solvable without pooling & 40 & -- \\
Dropped: shared facts do not mislead & 21 & -- \\
Dropped: shared facts do not point to the answer & -- & 16 \\
Admitted & 109 & 165 \\
Informed agents agree with the writer & .963 & .976 \\
\midrule
Training tasks & 78 & 119 \\
\quad with 4 / 6 / 8 private facts & 44 / 16 / 18 & 60 / 31 / 28 \\
Held-out tasks & 31 & 46 \\
\quad with 4 / 6 / 8 private facts & 19 / 6 / 6 & 28 / 9 / 9 \\
\bottomrule
\end{tabular}
\end{table}

\begin{table}[!htbp]
\caption{Harvest runs on the training tasks: share of runs in which at least one agent is right, as logged at the end of the run. One harvest log (\G{3}, lineage 1) was restarted and covers 134 of its 156 runs.}
\label{tab:harvest}
\centering
\small
\setlength{\tabcolsep}{4pt}
\begin{tabular}{@{}l cc cc@{}}
\toprule
 & \multicolumn{2}{c}{Hidden profile} & \multicolumn{2}{c}{Companion} \\
\cmidrule(lr){2-3} \cmidrule(l){4-5}
Played by & runs & any right & runs & any right \\
\midrule
$G_0$ (rows of $G_1$) & 156 & .385 & 238 & .992 \\
$G_0$ (rows of the stale control) & 156 & .385 & 238 & .996 \\
$G_0$, fact-forwarding protocol & 78 & .808 & 119 & 1.000 \\
$G_1$, lineage 1 & 156 & .949 & 238 & .983 \\
$G_1$, lineage 2 & 156 & .885 & 238 & .992 \\
$G_2$, lineage 1 & 156 & .949 & 238 & 1.000 \\
$G_2$, lineage 2 & 156 & .942 & 238 & .996 \\
$G_3$, lineage 1 & 134 & .963 & 238 & .992 \\
$G_3$, lineage 2 & 156 & .968 & 238 & .996 \\
\bottomrule
\end{tabular}
\end{table}

\FloatBarrier
\section{Settings}
\label{app:repro}

\begin{figure}[!htbp]
\centering
\includegraphics[width=0.92\linewidth]{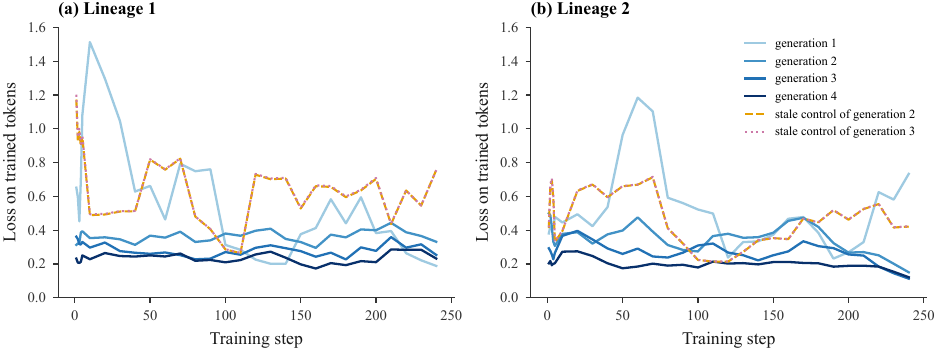}
\caption{Training loss on the trained tokens, logged on a single batch at steps 1 to 5 and then every ten steps, and smoothed over three logged values. Later generations start lower (Table~\ref{tab:training}), since their parent already writes turns like the ones it is trained on. The two stale controls of a lineage are trained on the same rows in the same order from different parents, and their loss ends higher than that of the generations they are compared with.}
\label{fig:loss}
\end{figure}

Table~\ref{tab:hyper} lists the settings. Serving uses vLLM with up to 32 concurrent sequences on one RTX~4080 (16\,GB). Training loads the parent in bfloat16, attaches the adapters, computes the loss only on the trained spans of each row with the output layer applied in chunks of 256 positions under gradient checkpointing, and follows the learning-rate schedule of the official trainer. The untrained model plays the training tasks with seeds 30 and 31 (36 and 37 for the control rows) and, as in the official chain, once under the fact-forwarding protocol (seed 4), which the operator uses to build the \G{1} rows. Figure~\ref{fig:loss} shows the logged training loss. The evaluation comprises 7{,}326 runs and 29{,}304 agent answers.

\begin{table}[!htbp]
\caption{Settings of the protocol, of training and of evaluation. None was tuned.}
\label{tab:hyper}
\centering
\footnotesize
\begin{tabular}{@{}lp{0.5\linewidth}@{}}
\toprule
Setting & Value \\
\midrule
Base model & Qwen3.5-4B, bfloat16 \\
Agents, rounds & 4, 3 \\
Sampling & temperature 1.0, thinking enabled \\
Context limit & 40{,}960 tokens \\
Adapter & rank 16, $\alpha = 32$, 248 linear layers of the text decoder, 32.5M parameters \\
Steps, batch & 240, 8 \\
Peak learning rate & $10^{-4}$, schedule of the official trainer \\
Row length limit & 12{,}000 tokens \\
Share of answer rows & 0.25 \\
First turns sampled & 4 per context, 788 contexts \\
Harvest seeds & $G_g$ plays $30 + 2g$ and $31 + 2g$, $g = 0, \dots, 3$ \\
Evaluation seeds & 6 to 9 (dial: 6, 7; baselines: 0 to 3) \\
Training time & 21 to 33 minutes per model \\
Peak GPU memory & about 13\,GB \\
\bottomrule
\end{tabular}
\end{table}

\end{document}